\pdfoutput=1
\RequirePackage[svgnames,table]{xcolor}
\documentclass[10pt,letterpaper]{omnireport}

\usepackage{graphicx}
\usepackage{pifont,tabularx}

\usepackage{microtype}

\usepackage{natbib}
\setcitestyle{square}

\usepackage{subcaption}
\usepackage{booktabs}

\usepackage{amsmath}
\usepackage{amssymb}
\usepackage{multirow}
\usepackage{amsfonts}
\usepackage[amssymb, thickqspace]{SIunits}
\usepackage{enumitem}

\usepackage[table]{xcolor}
\usepackage{arydshln}
\usepackage{algorithm}
\usepackage{algpseudocode}

\usepackage{url}
\usepackage[scaled=0.92]{zi4}
\usepackage{tikz}
\usetikzlibrary{calc, arrows.meta, positioning, shapes.misc, backgrounds, fit, decorations.pathreplacing}
\usepackage{fontawesome5}
\definecolor{omnimain}{HTML}{5E2028}
\definecolor{omnicoral}{HTML}{B04448}
\definecolor{omnigold}{HTML}{E5A548}
\definecolor{omnilight}{HTML}{F4DDAF}
\definecolor{omnibg}{HTML}{FBF5EC}
\definecolor{omnigray}{HTML}{6D6E71}
\definecolor{omnired}{HTML}{D93A3B}
\definecolor{omnigreen}{HTML}{008A17}
\newcommand{\sys}{\textsc{Omni-Agent}}
\newcommand{\bench}{\textsc{OmniSense-Bench}}
\newcommand{\cmark}{{\color{omnigreen}\ding{51}}}
\newcommand{\xmark}{{\color{omnired}\ding{55}}}

\crefname{figure}{Fig.}{Figs.}\Crefname{figure}{Fig.}{Figs.}
\crefname{table}{Table}{Tables}\crefname{section}{Sec.}{Secs.}\Crefname{section}{Sec.}{Secs.}
\crefname{appendix}{App.}{Apps.}\Crefname{appendix}{App.}{Apps.}

\newcommand{\papertitle}{Omni-Agent: Harnessing Agents for Any Modality}
\newcommand{\shorttitle}{Omni-Agent: Harnessing Agents for Any Modality}
\newcommand{\paperkeywords}{LLM agents, agent harness, omni-modality, multimodal perception, tool use}
\title{\papertitle}
\hypersetup{pdftitle={\shorttitle}, pdfkeywords={\paperkeywords}}
\reportheader{\includegraphics[height=8.6mm]{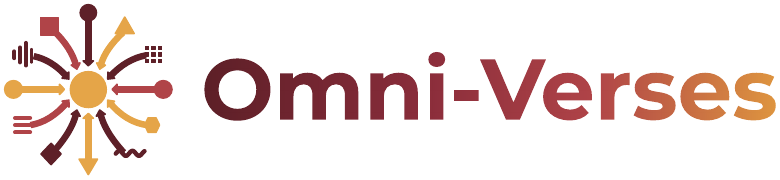}}{}

\author[1,\dagger]{Hao~Fei}
\author[2]{Mingyang~Hao}
\author[2]{Tianjie~Ju}
\author[2]{Bobo~Li}
\author[1,*]{Shengqiong~Wu}
\affiliation[1]{University of Oxford}
\affiliation[2]{National University of Singapore}
\authornote{\dagger}{Contact: \email{haofei7419@gmail.com}.}
\authornote{*}{Correspondence.}

\checkdata[\protect\faGlobe~~Project Page]{\href{https://omni-verses.github.io/Omni-Agent}{\texttt{https://omni-verses.github.io/Omni-Agent}}}
\checkdata[\protect\faGithub~~Code]{\href{https://github.com/Omni-Verses/Omni-Agent}{\texttt{https://github.com/Omni-Verses/Omni-Agent}}}

\abstract{The data that people and instruments produce extend far beyond text, images, audio and video: medical volumes, physiological and seismic signals, radar, 3D scans, and their combinations. Native omni-modal models ingest only 15 of the 126 modalities in the atlas we compile, and coding agents open almost any file yet often misread its content. We present \textbf{\sys{}}, an open-source agent harness that lets any LLM perceive, understand and reason over arbitrary modalities without training. It builds on one observation: modalities form an open set, whereas the data forms that carry them are closed. Its \emph{Sense} layer attaches perception operators to eleven such forms; they verify on the bytes how a file is decoded and read its content from coarse to fine. Its \emph{Mind} layer solves each question along independent trajectories and, wherever these disagree, measures the files again. We score perception and answers separately on ten backbones, three GPT models and seven open-weight models from 9B to 552B parameters. Over a tools-only agent, \sys{} improves perception on hard tasks by 10.1 points and overall answer accuracy by 8.8 points on average, with gains on every backbone. With GPT-6.2-sol it reaches 98.1\% perception accuracy and surpasses Claude Code with Claude Opus~5 by 12.5 points on hard tasks.
}

\begin{document}
\maketitle

\noindent\begin{minipage}{\textwidth}
\centering
\includegraphics[width=\textwidth]{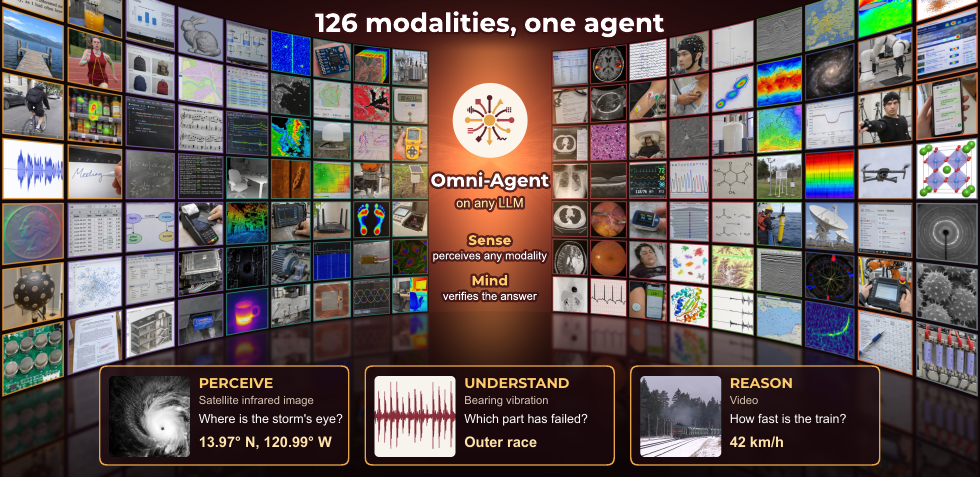}
\captionof{figure}{\textbf{\sys{} brings omni-modality to any LLM.} The wall shows the 126 modalities of our atlas (\cref{sec:omni}). \sys{} perceives, understands and reasons over them; the three questions are tasks from our evaluation (\cref{sec:bench}).}
\label{fig:cover}
\end{minipage}
\vspace{4pt}
\newpage

\section{Introduction}
\label{sec:intro}

\begin{figure*}[t]
\centering
\resizebox{\textwidth}{!}{\input{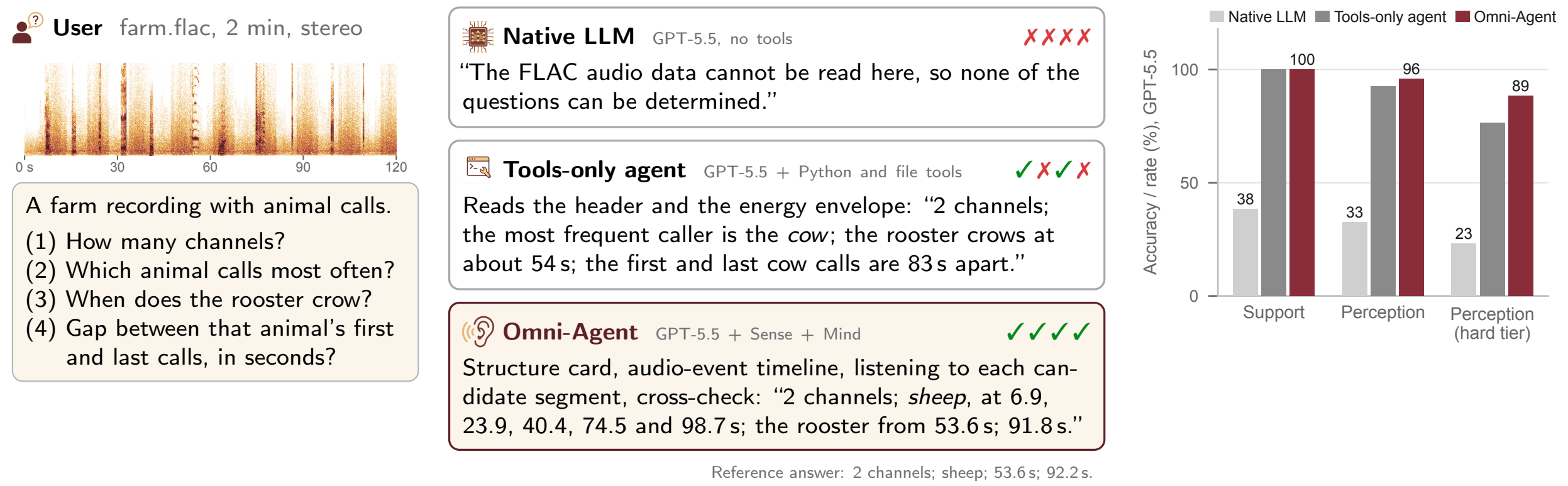}}
\caption{\textbf{Opening a file is only the first step.} Left: a two-minute stereo farm recording with four sub-questions. Middle: answers from three systems built on GPT-5.5. The native LLM cannot read the audio; a tools-only agent reads the header and the energy envelope, answers the structural question, and then mistakes the most frequent caller for a cow; \sys{} identifies the sheep from an audio-event timeline, confirms candidate segments by listening, and answers all four sub-questions within tolerance. Right: support, perception accuracy and hard-tier perception accuracy on the 150 test tasks with GPT-5.5.}
\label{fig:teaser}
\end{figure*}

Large language models (LLMs) are now routinely asked to work with the files people actually hold: a phone video of a laboratory procedure, a stereo field recording, a series of DICOM slices, an overnight EEG in EDF, a LiDAR scan, a seismogram in miniSEED. Two lines of work address such requests. Omni-modal foundation models extend the input space of the model itself to images, audio and video~\citep{hurst2024gpt4o,gemini2024gemini15,xu2025qwen25omni,wu2024nextgpt}. LLM agents leave the model unchanged and give it tools instead; coding agents such as Claude Code, Codex and OpenHands open files with programs, run analyses and inspect the results~\citep{yao2023react,wang2024codeact,wang2025openhands,anthropic2025claudecode,openai2025codex}.

Neither line reliably perceives arbitrary modalities. A native model receives only what its API accepts. Of the 126 modalities in the atlas we compile in \cref{sec:omni}, only 15 are multimedia that omni-modal models ingest, and GPT-5.5 can open the inputs of only 38\% of our test tasks, with a perception accuracy of 33\% (\cref{tab:main}). Coding agents open almost any file, yet opening a file and perceiving its content are different abilities. \Cref{fig:teaser} shows a typical case. Given a two-minute farm recording, a tools-only agent on GPT-5.5 reports the channel count from the header, then infers the animals from the energy envelope, names a cow where the recording contains a sheep, and derives a wrong interval from that misreading. Three properties make the problem hard. First, formats are long-tailed: reading a binary layout, a time base or a unit correctly requires format-specific knowledge, and a wrong guess still yields plausible numbers. Second, content perception, such as recognizing a sound event, counting speakers or locating a moment in a long video, requires modality-specific perception that generic code does not supply. Third, errors are silent, so a plausible misreading propagates to the final answer without any signal to the agent. Tool-augmented multimodal systems compose expert models through programs or tool calls~\citep{gupta2023visprog,suris2023vipergpt,shen2023hugginggpt,huang2024audiogpt}, but they target images, video or audio with a fixed set of experts, which does not extend to arbitrary files.

We study this setting as \emph{any-modality perception}: given one or more files in arbitrary formats and a question about them, a system must open the files, perceive their content and answer. To make ``any modality'' precise, we define modality, form and format as separate levels of description and compile an atlas of 126 modalities in nine families, classified along seven facets (\cref{sec:omni}). The atlas exposes a structure that a system can exploit: modalities form an open set, whereas the axis structures that carry them reduce to eleven data forms.

On this basis we present \textbf{\sys{}}, an open-source agent harness that adds two layers to any OpenAI-compatible LLM (\cref{fig:arch}). \emph{Sense} attaches perception operators to the eleven forms, so a finite operator set serves an open set of modalities. It verifies how a file is decoded on the bytes themselves, keeps long signals behind handles that the model queries, moves from an overview to full-resolution evidence, and consults perception experts for sound events, speakers, text and object tracks. \emph{Mind} verifies the answer: two replicas solve the task independently, and wherever they disagree with the main agent, a judge in a fresh context measures the files again. Disagreement thus triggers new evidence.

We evaluate \sys{} on 150 test tasks that score the perception of a signal separately from the reasoning built on it, with a hard tier that demands content perception beyond metadata and simple code (\cref{sec:bench}). The gains hold across model families and scales. On ten backbones, three GPT models and seven open-weight models from 9B to 552B parameters (DeepSeek, Qwen, GLM and Gemma), \sys{} improves hard-tier perception and overall answer accuracy on every one of them, by 10.1 and 8.8 points on average over a tools-only agent with the same backbone. With the GPT backbones it raises perception accuracy from 17--33\% for the native model to 84--98\%. With GPT-6.2-sol, \sys{} surpasses Claude Code with Claude Opus~5 by 12.5 points on the hard tier (96.9\% against 84.4\%) and uses about a third of its input tokens per task. With \sys{}, the open-weight DeepSeek-V4.1-Flash overtakes a tools-only GPT-5.5 on the hard tier, at 82.3\% against 76.4\% in perception and 78.1\% against 66.7\% in answers.

Our contributions are as follows.
\begin{itemize}[leftmargin=1.2em, itemsep=1pt, topsep=2pt]
  \item \sys{}, an open-source harness that lets any OpenAI-compatible LLM perceive arbitrary modalities through verified form-level operators (Sense) and settle disagreements by re-measuring the files (Mind), usable from a command line, a Python API, or as an MCP server inside existing coding agents.
  \item A definition and taxonomy of omni-modality: three levels of description, an atlas of 126 modalities in nine families, seven facets that each settle a decision of the agent, and eleven closed data forms on which perception operators are defined.
  \item An evaluation on ten backbones from 9B to 552B parameters, over test tasks that exercise 71 modalities and score perception separately from answers. \sys{} improves hard-tier perception and answer accuracy on all ten, and we analyze the gains by modality, difficulty, cost and cross-checking.
\end{itemize}

\section{Related Work}
\label{sec:related}

\paragraph{Multimodal and omni-modal models and their evaluation.} One line of work extends the inputs of the model itself. Alignment models map six to twelve modalities into a shared space or to a language model~\citep{girdhar2023imagebind,han2024onellm,zhang2023metatransformer}, any-to-any models connect modality encoders and decoders to an LLM~\citep{wu2024nextgpt,zhan2024anygpt}, and unified vision LLMs cover understanding, segmentation and generation of images and videos~\citep{fei2024vitron}. Commercial and open models now accept text, images and audio, and some accept video~\citep{hurst2024gpt4o,gemini2024gemini15,xu2025qwen25omni,xu2025qwen3omni}. Benchmarks follow the same set of modalities: MMMU tests expert-level reasoning over images~\citep{yue2024mmmu}, Video-MME over videos~\citep{fu2025videomme}, MMAU over audio~\citep{sakshi2025mmau}, and OmniBench over joint image, audio and text inputs~\citep{li2024omnibench}. In these benchmarks the inputs arrive in formats that the evaluated model can ingest directly, and a recent audit finds that frontier omni models often fail to process even the modalities they are expected to handle~\citep{patel2026modality}. \bench{} (\cref{sec:bench}) instead provides the raw files, including formats that no model ingests, and scores perception separately.

\paragraph{Tool-using agents and harnesses.} ReAct interleaves reasoning with actions~\citep{yao2023react}, Toolformer learns when to call APIs~\citep{schick2023toolformer}, and CodeAct uses executable code as the action space~\citep{wang2024codeact}. Agent harnesses for software engineering add file editing, shells and sandboxes~\citep{yang2024sweagent,wang2025openhands}, and coding agents such as Claude Code and Codex make this setting widely available~\citep{anthropic2025claudecode,openai2025codex}; the Model Context Protocol standardizes how such agents obtain new tools~\citep{anthropic2024mcp}. GAIA asks general assistants questions that require browsing, tool use and attached files~\citep{mialon2024gaia}, AgentBench evaluates LLMs as agents in interactive text environments~\citep{liu2024agentbench}, and OmniGAIA and TOBench extend tool-use evaluation to video, audio and images~\citep{li2026omnigaia,liu2026tobench}. Recent work also shows that the harness around a model can account for more performance variance than the choice of model~\citep{zhang2026stop}.

\paragraph{Multimodal agents and harnesses.} Tool-augmented multimodal systems compose vision and audio experts through programs or tool calls: VisProg and ViperGPT generate programs over vision modules~\citep{gupta2023visprog,suris2023vipergpt}, Visual ChatGPT, MM-REACT and HuggingGPT route requests to expert models~\citep{wu2023visualchatgpt,yang2023mmreact,shen2023hugginggpt}, Chameleon composes heterogeneous tools~\citep{lu2023chameleon}, AudioGPT covers speech, music and sound~\citep{huang2024audiogpt}, VideoAgent searches long videos~\citep{wang2024videoagent}, and Omni-Decision plans over omni-modal tools~\citep{ma2026omnidecision}. Two systems named OmniAgent study active perception of audio and video: \citet{tao2025omniagent} orchestrate unimodal tools with audio-guided, coarse-to-fine localization, and \citet{xing2026omniagent} train an omni-modal model to gather audio-visual cues on demand in long videos. Agent-Omni coordinates foundation models for text, images, audio and video under a master agent~\citep{lin2025agentomni}, and MUSE wraps a frozen multimodal LLM in a harness with perception tools, deterministic verification and repair for visual tasks~\citep{lu2026muse}. All of these systems operate on media that current models ingest. \sys{} starts from the raw file: its operators are defined on data forms, so they also serve signals, volumes, geometry and scientific formats without training, and disagreement between independent solutions triggers a new measurement on the file. Self-consistency~\citep{wang2023selfconsistency} and multi-agent debate~\citep{du2024debate} decide on the evidence already collected. On the output side, Omni-IO Skills equips agents with plug-and-play skills for generating and editing content in many modalities~\citep{li2026omniio}; \sys{} addresses the input side.

\section{Omni-Modality}
\label{sec:omni}

Supporting \emph{any} modality raises two prior questions: what counts as a modality, and which modalities exist. This section answers both. We separate modality, form and format as three levels of description (\cref{sec:omni-levels}), compile an atlas of 126 modalities (\cref{sec:omni-atlas}), and classify it along seven facets (\cref{sec:omni-views}). The analysis yields the property on which \sys{} is built: the set of modalities is open, whereas the set of data forms that carry them is closed (\cref{sec:omni-why}).

\subsection{Modality, form and format}
\label{sec:omni-levels}

\begin{figure*}[t]
\centering
\includegraphics[width=\textwidth]{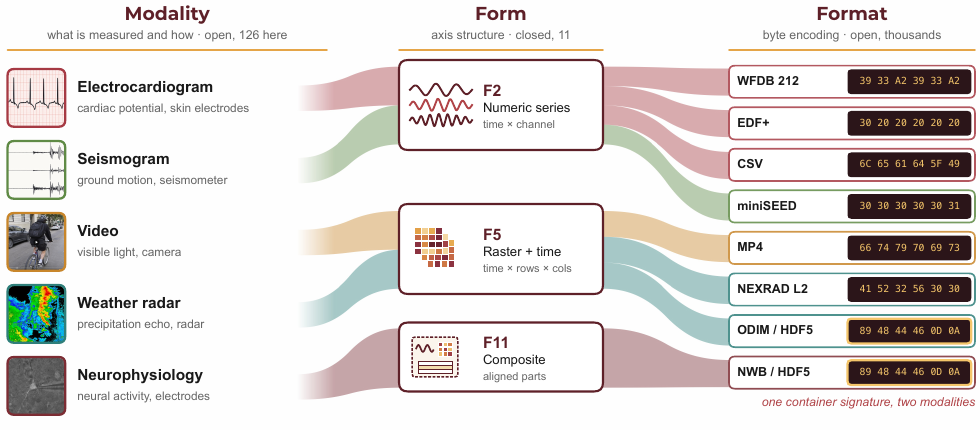}
\caption{\textbf{Three levels of description.} A modality is defined by what is measured, on which object and by which principle; a form by the axis structure of the data; a format by the byte layout, here shown with the leading bytes of actual files. One modality is stored in several formats, and one format carries several modalities, so the container signature alone does not identify the signal.}
\label{fig:levels}
\end{figure*}

\paragraph{Modality.} We characterize a digital record $r$ by the quantity $q(r)$ it registers, the object $o(r)$ it describes, and the principle $p(r)$ by which it is acquired. Two records belong to the same modality if and only if all three coincide,
\begin{equation}
r \sim r' \;\Longleftrightarrow\; \bigl(q(r), o(r), p(r)\bigr) = \bigl(q(r'), o(r'), p(r')\bigr),
\label{eq:modality}
\end{equation}
so a modality $m \in \mathcal{M}$ is an equivalence class of records, independent of how any record is stored. An electrocardiogram, a seismogram and a hyperspectral image are three modalities.

\paragraph{Form.} The form describes the axis structure of the data: the number of axes, whether each axis is ordered, and whether it is sampled regularly. A map $\varphi:\mathcal{M}\rightarrow\mathcal{F}$ assigns a form to every modality, where $\mathcal{F}=\{F_1,\dots,F_{11}\}$ contains ten elementary forms and one composite form whose parts are elementary (\cref{fig:forms}).

\paragraph{Format.} The format $t \in \mathcal{T}$ specifies how the values are laid out in bytes. Modalities and formats are in a many-to-many relation (\cref{fig:levels}): an electrocardiogram may be stored in WFDB, EDF+ or CSV, and an HDF5 container may hold a weather radar volume or a neural recording.

\paragraph{Reading a file.} Reading a file $b$ of format $t$ requires a decoder $D_t$ and the correct \emph{critical metadata} $\theta$,
\begin{equation}
x = D_t(b;\,\theta), \qquad \theta = (\text{byte layout},\ \text{time base},\ \text{scale and units},\ \text{orientation},\ \text{reference frame}).
\label{eq:read}
\end{equation}
In practice $\theta$ is often missing from the header, placed in a companion file, or contradicted by the data. For a wrong $\theta'$, $D_t(b;\theta')$ is usually still a well-formed array of the expected shape, and no exception is raised. We call this a \emph{silent misreading}. It is the failure that an agent must detect before any reasoning can be trusted, and it motivates the verification operators of \cref{sec:sense}.

\paragraph{Counting rule.} Statements such as ``supports $N$ modalities'' are comparable only at a fixed level, and \cref{eq:modality} fixes it. Formats of one modality count once, so ECG in WFDB and ECG in EDF form one entry. Modalities that share a container count separately, so a radar volume and a neural recording in HDF5 form two. Speech, music and environmental sound share their acquisition principle, form and formats, and are merged into one audio entry.

\subsection{An atlas of 126 modalities}
\label{sec:omni-atlas}

\begin{figure*}[p]
\centering
\includegraphics[width=0.972\textwidth]{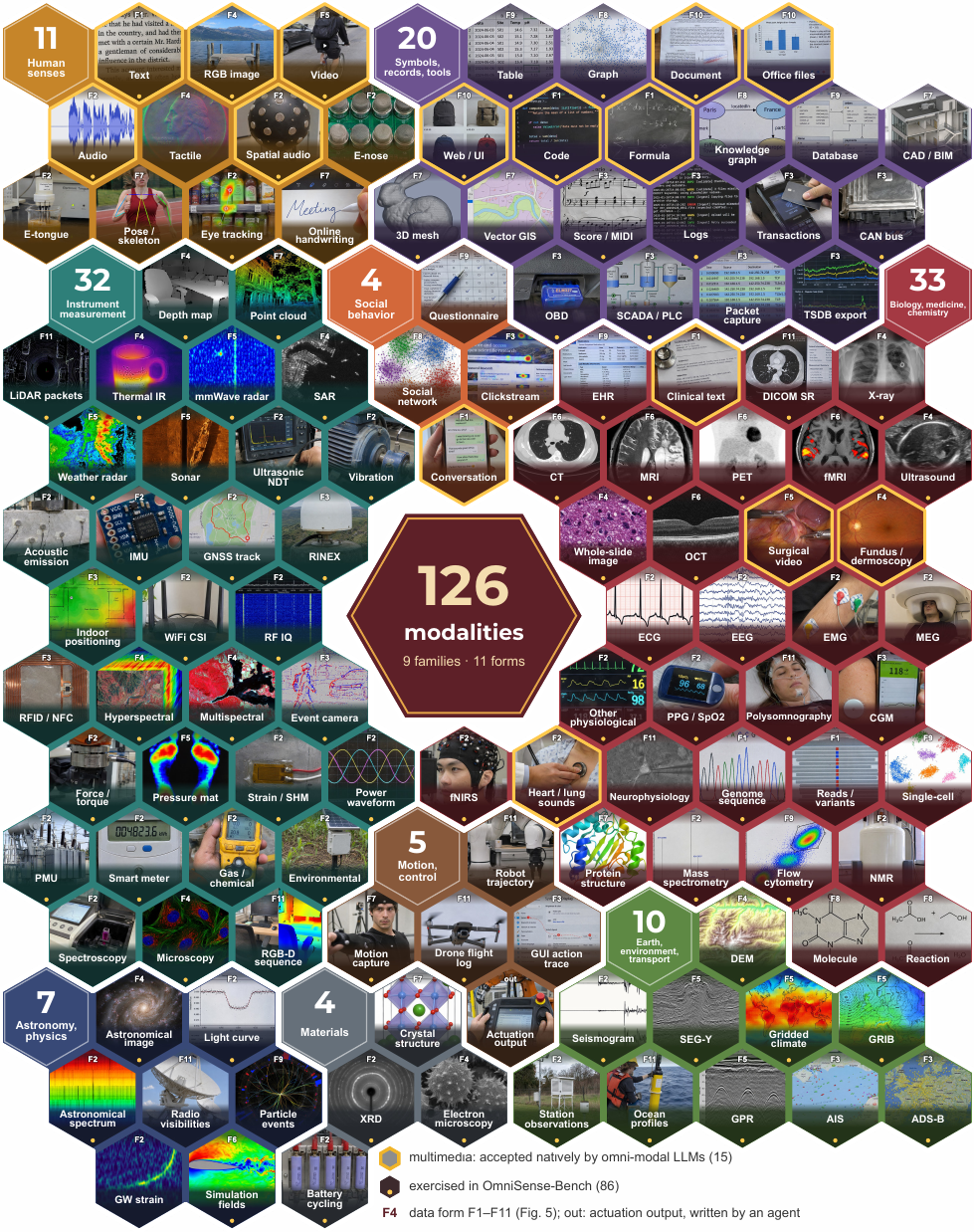}
\caption{\textbf{The omni-modality atlas.} Each cell is one of the 126 modalities, shown with its data form and a typical view, either rendered from a \bench{} recording or illustrative; each contiguous region is one of the nine families. Gold outlines mark the 15 multimedia modalities that omni-modal LLMs ingest natively, and gold dots the 86 modalities exercised in \bench{}.}
\label{fig:atlas}
\end{figure*}

\paragraph{Scope.} The atlas covers every signal or record that can be obtained as a digital file or stream. A smell is therefore out of scope, while the readings of an electronic nose are in scope. Emotion and attention are states inferred from other signals; the questionnaires, conversations and behavior logs that carry them are included. Commands sent to an actuator form one separate entry, since an agent writes them.

\paragraph{Construction.} We compiled the entries from a catalog of signal modalities extended with the data standards and public repositories of each discipline, applied \cref{eq:modality} to merge and split them, and grouped the result into nine families by the nature of the signal (\cref{fig:atlas}): human senses (11), instrument measurement (32), symbols, records and tools (20), biology, medicine and chemistry (33), social behavior (4), earth, environment and transport (10), motion and control (5), astronomy and physics (7), and materials (4). Instrument measurement and the biomedical family together hold half of the atlas.

\paragraph{Critical metadata.} Every entry records its form, its common formats, and the components of $\theta$ whose loss most often changes the meaning of the values: the Hounsfield rescale and the orientation of a CT volume; the byte order, reference system and no-data value of an elevation model; the sampling rate, sensor sensitivity and shaft speed of a vibration record. These fields define what Sense reports or verifies for each input. A new modality enters the atlas with a form, a list of formats and its critical metadata.

\subsection{Seven facets of the atlas}
\label{sec:omni-views}

\newcommand{\strip}[1]{\raisebox{-0.5\height}{\includegraphics[page=#1,width=3.62in]{figures/fig_viewstrips.pdf}}}
\newcommand{\facet}[2]{\begin{minipage}[c]{1.22in}\raggedright\textbf{#1}\\[-1pt]{\footnotesize\color{omnigray}#2}\end{minipage}}
\newcommand{\decides}[1]{\begin{minipage}[c]{1.42in}\raggedright\footnotesize #1\end{minipage}}
\begin{table*}[t]
\centering
\caption{\textbf{Seven facets of the atlas.} Each facet partitions the 126 modalities, with widths proportional to the number of modalities, and settles one decision that an agent takes before or while it reads a file.}
\label{tab:views}
\small
\setlength{\tabcolsep}{3.5pt}
\begin{tabular}{@{}lcl@{}}
\toprule
\textbf{Facet} & \textbf{Distribution over the 126 modalities} & \textbf{Decision for the agent} \\
\midrule
\facet{Origin}{Who can sense it?} & \strip{1} & \decides{Which values carry units that need a plausibility check} \\[17pt]
\facet{Maturity}{Are readers available?} & \strip{2} & \decides{Reuse a generic reader, a dedicated reader, or write one} \\[17pt]
\facet{Media}{Do players open it?} & \strip{3} & \decides{Pass to the model, or convert and measure first} \\[17pt]
\facet{Time}{Does it unfold in time?} & \strip{4} & \decides{Windows and spectra, or alignment by timestamp} \\[17pt]
\facet{Order}{How is it traversed?} & \strip{5} & \decides{Zoom by interval, by region, or by query} \\[17pt]
\facet{Structure}{Are fields explicit?} & \strip{6} & \decides{Compute, parse, or render and inspect} \\[17pt]
\facet{Discipline}{Who interprets it?} & \strip{7} & \decides{Units, frames and ranges that make a value sensible} \\
\bottomrule
\end{tabular}
\end{table*}

\begin{table}[!b]
\centering
\caption{\textbf{Modalities reached by representative systems and the cost of adding one.} Counts follow each paper's own definition of a modality.}
\label{tab:omnicompare}
\small
\setlength{\tabcolsep}{4pt}
\renewcommand{\arraystretch}{1.15}
\begin{tabularx}{\textwidth}{@{}>{\raggedright\arraybackslash}p{3.9cm}X>{\raggedright\arraybackslash}p{4.3cm}@{}}
\toprule
\textbf{System} & \textbf{Modalities} & \textbf{Adding a modality} \\
\midrule
Omni-modal LLMs~\citep{hurst2024gpt4o,gemini2024gemini15,xu2025qwen25omni} & text, image, audio, video & retraining the model \\
ImageBind~\citep{girdhar2023imagebind} & 6: image, text, audio, depth, thermal, IMU & training an encoder aligned to images \\
OneLLM~\citep{han2024onellm} & 8: image, video, audio, point cloud, depth, normal map, IMU, fMRI & training a tokenizer, then aligning it to the LLM \\
Meta-Transformer~\citep{zhang2023metatransformer} & 12: text, image, point cloud, audio, video, infrared, hyperspectral, X-ray, time series, tabular, IMU, graph & training a tokenizer and task heads around a frozen encoder \\
Coding agents~\citep{wang2025openhands,anthropic2025claudecode,openai2025codex} & any file a program can read & code written at run time \\
\midrule
\sys{} (ours) & 126 in the atlas, 86 exercised in \bench{} & a reader at run time; form-level operators are inherited, without training \\
\bottomrule
\end{tabularx}
\end{table}

Families organize the atlas by subject but do not prescribe how an entry is processed. We therefore classify every modality along seven independent facets (\cref{tab:views}). Within a facet the categories are disjoint and exhaustive; across facets a modality is classified independently, so a tactile array is human-perceivable and at the same time non-multimedia. Three facets quantify the distance between current systems and omni-modality. By origin, 80 modalities (63\%) are instrument measurements of quantities that humans cannot sense or quantify. By maturity, 84 (67\%) are professional formats that require a dedicated reader and its metadata, and another 25 are long-tail formats for which a reader is written at run time. By media, only 15 (12\%) can be displayed by generic players. The other four determine how the data are traversed and computed on: 76 modalities are structured, 41 must be rendered and inspected, 58 are regular time series, and 18 arrive as irregular events.

\subsection{Open modalities, closed forms}
\label{sec:omni-why}

\begin{figure*}[t]
\centering
\includegraphics[width=\textwidth]{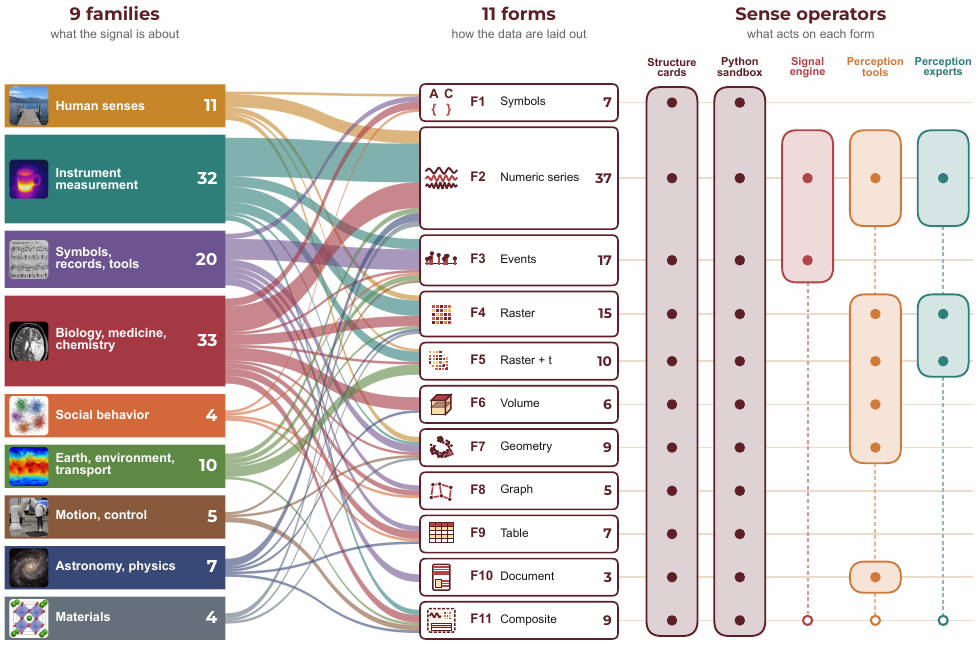}
\caption{\textbf{From families to forms to operators.} Left to middle: the 126 modalities flow from nine families into eleven forms, with ribbon widths proportional to the number of modalities (actuation output has no input form). Right: the Sense operators that act on each form. Open markers: operators that act on the parts of a container.}
\label{fig:forms}
\end{figure*}

\paragraph{Training does not scale to the atlas.} Omni-modal models extend their inputs by training (\cref{tab:omnicompare}). Frontier LLMs accept text, images, audio and video; ImageBind, OneLLM and Meta-Transformer bind six to twelve modalities, each with its own tokenizer or encoder. In the atlas, these inputs amount to the 15 multimedia entries and about ten others, such as depth, IMU and fMRI, and every further entry requires another round of training. $\mathcal{M}$ grows with each new instrument, so a system that covers it must extend without training.

\paragraph{Correct reading depends on critical metadata.} Professional and long-tail modalities account for 109 of the 126 entries (87\%). Generic code opens many of them, yet the result is correct only under the right $\theta$ in \cref{eq:read}. An agent must therefore establish $\theta$ from the file and verify it against the data.

\paragraph{Forms are closed, so operators are shared.} \Cref{fig:forms} maps families to forms. The biomedical family alone spans ten forms, and numeric series, event sequences, rasters and geometry each recur in six families. An operator built for one family would thus be rebuilt for every other family with the same form. We attach operators to forms instead. If $\mathcal{O}_f$ denotes the operators defined on form $f$, a modality $m$ is served by
\begin{equation}
\mathcal{O}(m) = \mathcal{O}_{\varphi(m)}, \qquad \mathcal{O} = \bigcup_{f \in \mathcal{F}} \mathcal{O}_f \ \text{ finite, while } \mathcal{M} \text{ is open},
\label{eq:operators}
\end{equation}
and a composite container is served by the operators of its parts. A new modality inherits every operator of its form, and the marginal cost reduces to a decoder $D_t$, which an LLM can write at run time.

\paragraph{Signals co-occur.} Nine entries are themselves containers of aligned signals, among them polysomnography, RGB-D sequences, drone flight logs and robot trajectories, and 46 of the 238 tasks in \bench{} involve several modalities. Perception must therefore include alignment in time and space, which \bench{} scores explicitly (\cref{sec:bench}).

\section{\sys{}}
\label{sec:method}

\begin{figure*}[t]
\centering
\includegraphics[width=\textwidth]{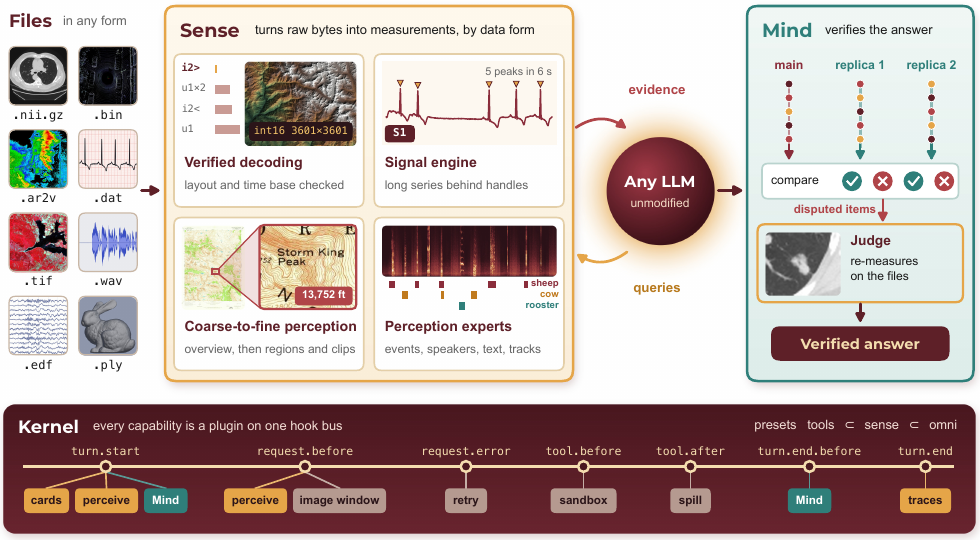}
\caption{\textbf{Architecture of \sys{}.} Sense converts files of any modality into bounded, verified measurements through four groups of form-level operators, and the unmodified LLM queries them in a loop. Mind solves the task along independent trajectories, isolates the sub-questions on which they disagree, and has a fresh-context judge re-measure these on the files. Both layers are plugins on the hook bus of a small kernel. The views inside the panels are computed from \bench{} files.}
\label{fig:arch}
\end{figure*}

\sys{} turns an unmodified LLM into an agent that perceives files of any modality and verifies what it concludes from them (\cref{fig:arch}). We first formulate perception as bounded measurement (\cref{sec:formulation}), then describe the kernel (\cref{sec:kernel}), the \textbf{Sense} layer, which obtains the measurements (\cref{sec:sense}), and the \textbf{Mind} layer, which verifies the answer (\cref{sec:mind}).

\subsection{Perception as bounded measurement}
\label{sec:formulation}

A task is a pair $(q, \mathcal{B})$ of a question with sub-questions $q_1,\dots,q_K$ and a set of files $\mathcal{B}=\{b_1,\dots,b_n\}$. Most files have no native input channel, and many exceed the context window. \sys{} therefore keeps them outside the model. At step $t$ the LLM $\pi$ selects an operator $o_t$ from the set $\mathcal{O}$ of \cref{eq:operators} with arguments $a_t$, and receives an observation $z_t$ of bounded size:
\begin{equation}
(o_t, a_t) \sim \pi(\,\cdot \mid q, z_{1:t-1}), \qquad z_t = o_t(\mathcal{B};\,a_t), \quad |z_t| \le C, \qquad \hat{y} = \pi(q, z_{1:T}).
\label{eq:loop}
\end{equation}
The answer $\hat{y}$ can only be as reliable as the observations, which places the burden on $\mathcal{O}$ and on the check of $\hat{y}$. Three principles govern the design.
\begin{itemize}[leftmargin=1.2em, itemsep=2pt, topsep=3pt]
  \item \textbf{P1. Form-level operators.} Operators are defined on the eleven forms, so a finite set serves an open set of modalities and a new modality inherits the operators of its form.
  \item \textbf{P2. Verified, query-driven measurement.} An observation answers a specific query, moves from coarse to fine, and reports the evidence on which it rests; the critical metadata $\theta$ are tested against the bytes before they are used.
  \item \textbf{P3. Disagreement triggers measurement.} When independent trajectories reach different conclusions, the dispute is settled by measuring the files again.
\end{itemize}

\subsection{A hook-based kernel}
\label{sec:kernel}

The kernel implements the loop of \cref{eq:loop}: it holds the conversation, calls the backbone through an OpenAI-compatible API, and dispatches operators. It exposes the life cycle of a turn as a bus of twelve typed hooks, from \texttt{turn.start} through \texttt{request.before}, \texttt{tool.before} and \texttt{tool.after} to \texttt{turn.end.before}. A \emph{notify} hook broadcasts an event. An \emph{intercept} hook passes a payload through its subscribers in order, and each subscriber may rewrite it, block it, or ask the model to continue. Every capability is a plugin that subscribes to hooks and registers operators, following the design of DeepSeek Harness~\citep{deepseek2026harness}. Structure cards enter at \texttt{turn.start}, the sandbox policy acts at \texttt{tool.before}, and the bound $C$ is enforced at \texttt{tool.after}, where outputs beyond 8{,}000 characters are written to a file and replaced by an excerpt with a pointer; images are bounded in the same way at \texttt{request.before}. Mind launches its replicas at \texttt{turn.start} and then checks the answer.

A \emph{preset} is a YAML list of plugins that may extend another preset. The three presets nest, $\texttt{tools} \subset \texttt{sense} \subset \texttt{omni}$, so the systems compared in \cref{sec:exp} run the same code under different configurations. The \texttt{tools} preset contains five generic operators (list files, read text, run Python in a sandbox, view an image, keep a plan) and serves as the tools-only baseline. The replicas and the judge of Mind are further instances of the same kernel, each built from its own preset.

\subsection{Sense: verified perception at the level of forms}
\label{sec:sense}

\begin{figure*}[t]
\centering
\includegraphics[width=\textwidth]{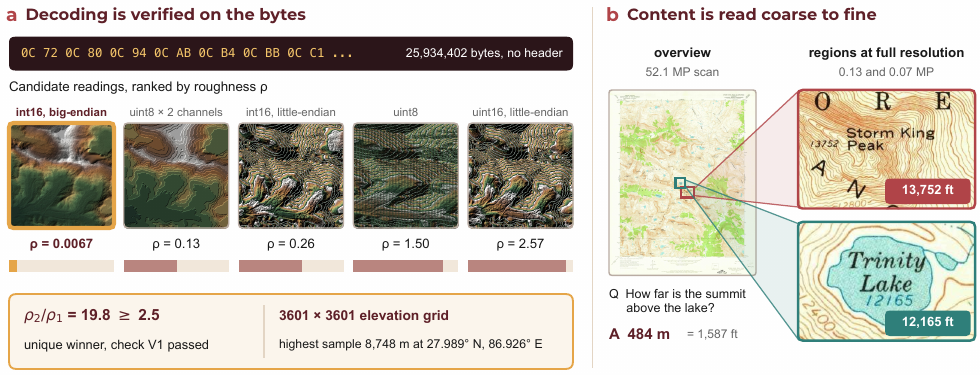}
\caption{\textbf{Two mechanisms of Sense on \bench{} files.} (a) A headerless elevation tile is decoded under every candidate layout. The correct layout has a roughness $\rho$ that is 19.8 times lower than that of the runner-up, so the decoding passes verification, and the highest decoded sample falls on Mount Everest. The bars show $\rho$ on a logarithmic scale. (b) An elevation question on a 52-megapixel map scan. The model locates two regions on the overview and reads both labels at full resolution.}
\label{fig:sense}
\end{figure*}

Sense realizes the decoder $D_t$ of \cref{eq:read} and the operators $\mathcal{O}_f$ in four groups. The first two remove silent misreadings of long-tailed formats, and the last two recover content that generic code cannot extract.

\paragraph{Structure cards and verified decoding.} At the start of a turn, a format-agnostic dumper identifies every file from its bytes and attaches a card with the fields of $\theta$ that the file declares, such as streams, sampling rates, array shapes, units, voxel spacing and orientation.

When $\theta$ is undeclared, Sense estimates it and tests the estimate on the bytes. For a headerless binary, a candidate layout $c$ combines a data type, a byte order and an interleaving of 1 to 4 channels. The operator decodes the file under every admissible $c$ into a matrix $x^{(c)}$ with channels $j$ and scores its \emph{roughness},
\begin{equation}
\rho(c) \;=\; \lambda(c)\cdot \operatorname*{median}_{j}\; \frac{\operatorname{mean}_i \bigl|x^{(c)}_{i+1,j}-x^{(c)}_{i,j}\bigr|}{\operatorname{std}_i\, x^{(c)}_{i,j}}, \qquad
c^\star=\arg\min_c \rho(c)\ \text{ is accepted iff }\ \frac{\rho_{(2)}}{\rho_{(1)}} \ge \tau,
\label{eq:rough}
\end{equation}
where $\rho_{(1)}$ and $\rho_{(2)}$ are the two lowest scores of layouts that decode to different values, $\tau=2.5$, and $\lambda(c)=10$ if an unsigned multi-byte type wraps around (more than 0.1\% of its steps exceed half of its range) and $1$ otherwise. Sampled signals vary smoothly along their axes, whereas a wrong byte order, width or interleaving introduces large jumps between neighboring samples (\cref{fig:sense}a). Below the margin $\tau$, the layout is marked as unresolved. Time bases are verified in the same spirit: the median step of a timestamp column gives the sampling rate, which is accepted only for regular steps and compared with the rate stated in the header.

\paragraph{Signal engine.} Long numeric series (CSV, miniSEED, EDF or raw binary) are opened as \emph{handles}. The samples stay in the engine, and the model queries them through a min/max envelope, spectra, windowed statistics, peaks and onsets. The envelope compresses a recording of any length into 300 bins and preserves the extremes of each bin, so a transient of a single sample remains visible in an hour-long record. Peak detection adapts its thresholds to the data and groups peaks by shape, which helps to separate, for example, ectopic from normal heartbeats.

\paragraph{Coarse-to-fine perception.} An overview has a fixed size, so its resolution falls as the input grows. Sense therefore separates \emph{where to look} from \emph{what is there}. An adapter renders each input into an overview, such as a frame mosaic, a waveform with its spectrogram, or orthogonal slices. The model then selects a location $u$ and calls a zoom operator that returns the content at native resolution,
\begin{equation}
z_0 = \textsc{Overview}(b), \qquad u_{k+1} \sim \pi(\,\cdot \mid q, z_{0:k}), \qquad z_{k+1} = \textsc{Zoom}(b;\,u_{k+1}),
\label{eq:zoom}
\end{equation}
where $u$ is a time range, an image region, a slice or a viewpoint. \texttt{look} returns frames, regions, slices and views, \texttt{listen} sends an audio segment with a question to an audio-capable model, and \texttt{transcribe} returns speech with word timestamps from Whisper~\citep{radford2023whisper}. Overviews serve localization only: counts, moments and identities require evidence from a zoom operator (\cref{fig:sense}b).

\paragraph{Perception experts.} Some content remains difficult at full resolution, such as counting overlapping speakers. Four experts wrap established models: \texttt{audio\_events} locates AudioSet classes~\citep{gemmeke2017audioset} in time with the Audio Spectrogram Transformer~\citep{gong2021ast}; \texttt{diarize} estimates the number of speakers by clustering ECAPA-TDNN embeddings~\citep{desplanques2020ecapa,ravanelli2021speechbrain}; \texttt{ocr} applies Tesseract~\citep{smith2007tesseract}; and \texttt{track} follows COCO object classes~\citep{lin2014coco} with YOLOv8~\citep{jocher2023yolov8} and ByteTrack~\citep{zhang2022bytetrack}. Every result is a hypothesis with time segments or a confidence, which the model confirms on the spectrogram, on the frames or by listening.

\subsection{Mind: disagreement-gated re-measurement}
\label{sec:mind}

\begin{figure*}[t]
\centering
\includegraphics[width=\textwidth]{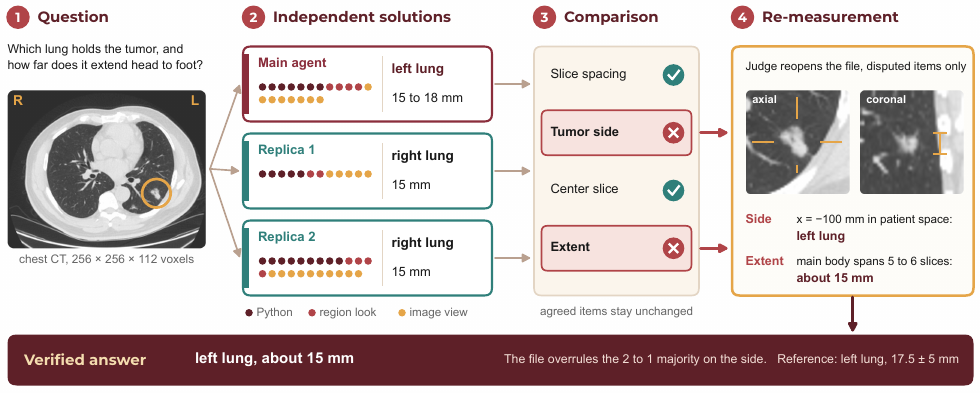}
\caption{\textbf{A recorded run of Mind (GPT-5.5, chest CT).} Three trajectories answer independently; dots are their operator calls, grouped by type. Comparison isolates two disputed sub-questions. The judge reorients the volume to patient space, locates the tumor in the left lung against a two-to-one majority, and settles the extent at about 15\,mm. Both values agree with the expert annotation.}
\label{fig:mindcase}
\end{figure*}

Perception errors are consistent within a trajectory: once an agent has attributed a call to a cow, asking it to reflect repeats the premise. Mind obtains independent evidence and spends additional computation only where the evidence conflicts (\cref{alg:mind}).

\begin{algorithm}[b]
\caption{Mind: disagreement-gated re-measurement}
\label{alg:mind}
\small
\begin{algorithmic}[1]
\Require question $q$ with sub-questions $q_1,\dots,q_K$; files $\mathcal{B}$; backbone $\pi$; judge model $\pi_J$; number of replicas $R$. \textsc{Solve} runs in a fresh context and returns the answer $\hat{y}$ and the executed code $c$
\State \textbf{in parallel:} main agent $(\hat{y}^{(0)}, c^{(0)}) \gets \textsc{Solve}(\pi, q, \mathcal{B})$; replicas $(\hat{y}^{(i)}, c^{(i)}) \gets \textsc{Solve}(\pi, q, \mathcal{B})$, $i=1,\dots,R$
\State $\mathcal{D} \gets \{\,k : \exists\, i \ge 1,\ \hat{y}^{(i)}_k \neq \varnothing \,\wedge\, \hat{y}^{(i)}_k \not\equiv \hat{y}^{(0)}_k \,\}$ \Comment{disputed sub-questions}
\If{$\mathcal{D} = \varnothing$} \Return $\hat{y}^{(0)}$ \EndIf
\State $v \gets \textsc{Judge}\bigl(\pi_J, \{q_k\}_{k\in\mathcal{D}}, \{\hat{y}^{(i)}, c^{(i)}\}_{i=0}^{R}, \mathcal{B}\bigr)$ \Comment{locates the difference, re-measures on $\mathcal{B}$}
\For{$k \in \mathcal{D}$}
  \State $\hat{y}^{(0)}_k \gets v_k$ unless the main agent demonstrates on $\mathcal{B}$ a concrete error in $v_k$
\EndFor
\State \Return $\hat{y}^{(0)}$
\end{algorithmic}
\end{algorithm}

\paragraph{Independent trajectories.} At the start of the turn, $R=2$ replicas begin the same task in parallel with the main agent, each with a fresh context, its own copy of the inputs and all Sense operators. An error escapes the gate only if every replica repeats it or gives no conclusion.

\paragraph{Gate.} When the main agent submits an answer, a comparison call extracts the conclusion for each sub-question from all trajectories and tests equivalence $\equiv$: numbers within 2\% after unit conversion, times within the requested precision, and counts, labels and orders identical. An abstaining main answer ($\varnothing$) is disputed as soon as a replica reaches a conclusion.

\paragraph{Judge.} For a non-empty $\mathcal{D}$, a judge starts in a fresh context with the disputed sub-questions, all answers and the code that each trajectory executed. It locates where the readings diverge, for example in the decoding, units, axis order or time base, and settles each difference by measuring the files again. The judge may therefore overrule a majority, as in \cref{fig:mindcase}, or reject all answers. Sub-questions outside $\mathcal{D}$ remain unchanged.

The cost adapts to the backbone, because the judge runs only for $\mathcal{D}\neq\varnothing$ (\cref{sec:mind-exp}). By default the judge is the backbone itself ($\pi_J=\pi$); in our experiments, only GPT-5.4-mini uses a stronger judge (GPT-5.5).

\subsection{Interfaces}
\label{sec:usage}

\sys{} is available as a command line tool, a Python library and an MCP server. \texttt{omni-agent run} answers a question over a set of files, and \texttt{Agent(preset, model).ask(question, files)} is the equivalent Python call; any plugin option can be overridden from either. \texttt{omni-agent mcp} exposes the Sense operators and complete runs through the Model Context Protocol~\citep{anthropic2024mcp}, which equips existing coding agents such as Claude Code, Codex and Cursor with the same perception. The backbone is any model behind an OpenAI-compatible endpoint, and the audio model of \texttt{listen} and \texttt{transcribe} is configured separately, so the entire stack can run on open weights. Every run stores its inputs, intermediate files and a complete event log (\cref{fig:mindcase}).

\section{\bench{}}
\label{sec:bench}

\begin{figure*}[t]
\centering
\includegraphics[width=\textwidth]{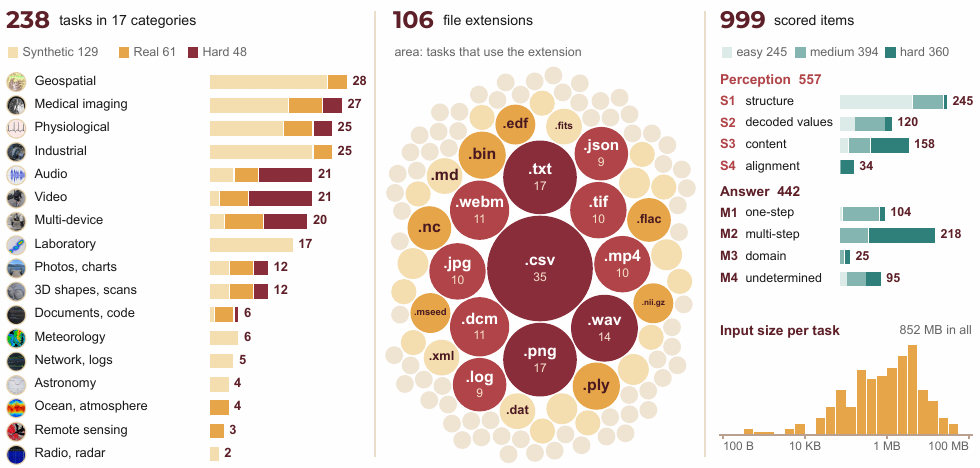}
\caption{\textbf{Composition of \bench{}.} Left: tasks by category and tier. Middle: the 106 file extensions of the inputs. Right: scored items by layer, type and difficulty, and the distribution of input sizes on a logarithmic scale.}
\label{fig:bench}
\end{figure*}

A benchmark that scores only the final answer assigns the same zero to a system that misreads a file and to one that reasons incorrectly. \bench{} separates the two. It asks whether a system can open files of any modality, whether it perceives their content correctly, and whether it answers questions that build on this perception. It contains 238 tasks with 999 scored items over 17 categories and 106 file extensions (\cref{fig:bench}), divided into a development and a test split (\cref{tab:bench}).

\subsection{Task design}
\label{sec:bench-design}

\begin{table}[t]
\centering
\caption{\textbf{Splits of \bench{}.} Perception and answer items are the two scored layers.}
\label{tab:bench}
\small
\setlength{\tabcolsep}{4.6pt}
\begin{tabular}{@{}lrrrrrrrrrr@{}}
\toprule
 & & \multicolumn{3}{c}{Tier} & & & \multicolumn{2}{c}{Input} & \multicolumn{2}{c}{Scored items} \\
\cmidrule(lr){3-5}\cmidrule(lr){8-9}\cmidrule(l){10-11}
Split & Tasks & Synthetic & Real & Hard & Categories & Extensions & Multi-file & Size & Perception & Answer \\
\midrule
Development & 88 & 52 & 20 & 16 & 16 & 48 & 33 & 300\,MB & 196 & 146 \\
Test & 150 & 77 & 41 & 32 & 16 & 86 & 58 & 552\,MB & 361 & 296 \\
\midrule
All & 238 & 129 & 61 & 48 & 17 & 106 & 91 & 852\,MB & 557 & 442 \\
\bottomrule
\end{tabular}
\end{table}

\paragraph{Format.} A task consists of a question and a folder of input files, the only material a system receives. The question contains two to six sub-questions, each scored as one item against a reference value with a tolerance.

\paragraph{Two layers of items.} \emph{Perception items} concern the signal itself: structure and metadata (S1), decoded values (S2), content (S3), that is, what is seen or heard, how often, where and when, and alignment across modalities (S4). \emph{Answer items} build on perception: single-step computation (M1), multi-step or cross-modal reasoning (M2), domain judgment (M3), and recognizing that the inputs do not determine the answer (M4).

\paragraph{Three tiers.} \emph{Synthetic} tasks are generated by scripts with exact ground truth and target the critical metadata of \cref{eq:read}, such as headerless binaries, irregular time bases and headers that contradict the data; \emph{real} tasks start from public recordings. \emph{Hard} tasks isolate content perception from format handling: at least two items per task are S3 or S4 items that metadata, simple statistics and thresholding cannot answer, such as sound events, moments in videos of one to five minutes, small text and dense charts, 3D and medical semantics, and the alignment of devices without a shared clock. The tools-only GPT-5.5 agent drops from 99.4\% perception accuracy on synthetic tasks to 76.4\% on hard ones (\cref{tab:main}).

\subsection{Construction and quality control}
\label{sec:bench-build}

\paragraph{Sources.} Real and hard tasks draw on public recordings of sound and speech~\citep{piczak2015esc50,carletta2005ami,panayotov2015librispeech,kominek2004arctic}, physiological signals~\citep{goldberger2000physionet,moody2001mitbih}, medical volumes~\citep{clark2013tcia}, driving scenes and 3D shapes~\citep{geiger2012kitti,wu2015modelnet}, satellite and radar observations~\citep{drusch2012sentinel2,schmit2017goesr,ansari2018nexrad}, seismograms~\citep{iris_fdsn,asl1988iu} and bearing vibration~\citep{cwru_bearing,smith2015cwru}, and on media from Wikimedia Commons\footnote{\url{https://commons.wikimedia.org}}. We crop, resample or convert the recordings, remove identifying metadata, and write new questions.

\paragraph{References.} References for structure and values are computed from the files; references for content come from the annotations of the source dataset or from checks with several independent methods (frame inspection, listening, programmatic detection). Only objective quantities are asked, and questions that can be answered without opening the files are discarded.

\paragraph{Splits and release.} The 88 development tasks were used while building \sys{}, and the 150 test tasks were frozen before any system was run on them. All tasks are released with inputs, runner and scorer, in Chinese (the language of our evaluation) and English, for non-commercial research under the source terms.

\subsection{Coverage of the atlas}
\label{sec:omni-coverage}

We mapped the input files of every task to atlas entries, using GPT-5.5 on the task description and file list followed by manual spot checks. \bench{} exercises 86 of the 126 modalities (71 in the test split), all nine families and all eleven forms (gold dots in \cref{fig:atlas}), an order of magnitude more than the text, image, audio and video inputs of existing multimodal benchmarks~\citep{yue2024mmmu,fu2025videomme,sakshi2025mmau,li2024omnibench}. Coverage is highest where native models have no input channel: 76\% of the long-tail modalities (19 of 25) and 69\% of the professional ones (58 of 84), against 53\% of the common ones (9 of 17).

\subsection{Metrics}
\label{sec:bench-metrics}

Systems answer in free text. An extractor model (GPT-5.5) maps each answer to one value per item, and a script compares the value with the reference under the tolerance of the item. We report three task-level metrics, averaged over tasks: \emph{support}, whether at least one structure item is correct, which indicates that the system opened the inputs; \emph{perception accuracy}, the mean score of the S items; and \emph{answer accuracy}, the mean score of the M1--M3 items. M4 items are reported separately in \cref{app:m4}.

\section{Experiments}
\label{sec:exp}

\begin{table*}[t]
\centering
\caption{Main results on the \bench{} test split (150 tasks) with closed-source backbones. Support is the share of tasks whose
inputs the system could open; perception and answer accuracy are averaged per task over scored items (answer: M1--M3).
Tokens: median input tokens per task, including replicas and the judge. Best value per backbone in~bold.}
\label{tab:main}
\small
\setlength{\tabcolsep}{5pt}
\begin{tabular}{l c cccc cc r}
\toprule
 & & \multicolumn{4}{c}{Perception accuracy (\%)} & \multicolumn{2}{c}{Answer acc. (\%)} & \\
\cmidrule(lr){3-6}\cmidrule(lr){7-8}
System & Support (\%) & Synthetic & Real & Hard & All & Hard & All & Tokens \\
\midrule
\multicolumn{9}{l}{\textit{GPT-5.4-mini}} \\
Native LLM & 19.2 & 18.8 & 16.4 & 13.5 & 17.0 & 5.2 & 5.7 & $<$1k \\
Tools-only agent & 90.4 & 78.1 & 58.7 & 45.1 & 65.8 & 15.6 & 29.4 & 36k \\
\sys{} (Sense) & 89.6 & 75.1 & 66.0 & 49.0 & 67.0 & 24.0 & 33.5 & 53k \\
\rowcolor{omnibg} \sys{} (Sense+Mind) & \textbf{96.7} & \textbf{92.2} & \textbf{81.2} & \textbf{67.7} & \textbf{84.0} & \textbf{58.3} & \textbf{64.6} & 440k \\
\midrule
\multicolumn{9}{l}{\textit{GPT-5.5}} \\
Native LLM & 38.4 & 38.5 & 28.7 & 23.3 & 32.6 & 18.8 & 18.3 & $<$1k \\
Tools-only agent & \textbf{100.0} & 99.4 & 92.5 & 76.4 & 92.6 & 66.7 & 85.6 & 85k \\
\sys{} (Sense) & \textbf{100.0} & 99.6 & 93.6 & 85.1 & 94.9 & 85.4 & 89.4 & 94k \\
\rowcolor{omnibg} \sys{} (Sense+Mind) & \textbf{100.0} & \textbf{100.0} & \textbf{93.9} & \textbf{88.5} & \textbf{95.9} & \textbf{87.5} & \textbf{90.6} & 333k \\
\midrule
\multicolumn{9}{l}{\textit{GPT-6.2-sol}} \\
Native LLM & 36.4 & 37.9 & 25.2 & 21.9 & 31.0 & 14.6 & 20.2 & $<$1k \\
Tools-only agent & \textbf{100.0} & \textbf{100.0} & \textbf{97.3} & 94.8 & \textbf{98.1} & 87.5 & 93.5 & 35k \\
\sys{} (Sense) & \textbf{100.0} & \textbf{100.0} & 96.1 & 96.2 & \textbf{98.1} & \textbf{94.8} & 94.9 & 48k \\
\rowcolor{omnibg} \sys{} (Sense+Mind) & 99.7 & 99.8 & 95.8 & \textbf{96.9} & \textbf{98.1} & \textbf{94.8} & \textbf{95.4} & 147k \\
\bottomrule
\end{tabular}
\end{table*}

\subsection{Setup}
\label{sec:setup}

\paragraph{Systems.} We compare four systems on the same backbones. The \emph{native LLM} receives the question and the files in the forms its API accepts: text files inline (up to 300k characters per file), images as image inputs, and every other file by name and size only. The \emph{tools-only agent} is the base preset of \sys{} with the five generic tools of \cref{sec:kernel} and a Python environment with common scientific libraries and \texttt{ffmpeg}. \emph{\sys{} (Sense)} adds the four Sense components, and \emph{\sys{} (Sense+Mind)} adds the cross-check of \cref{sec:mind}; all agents share the same system prompt. As an external reference we run Claude Code~\citep{anthropic2025claudecode} with Claude Opus~5 on the same task directories with a 25-minute limit per task.

\paragraph{Backbones.} GPT-5.4-mini, GPT-5.5 and GPT-6.2-sol (medium reasoning effort) are called through an Azure OpenAI endpoint. Seven open-weight models are served with vLLM~\citep{kwon2023vllm} from the official checkpoints: DeepSeek-V4.1-Flash (552B parameters, release 1214)~\citep{deepseek2026v41flash}, Qwen3.5-122B-A10B (122B) and Qwen3.5-9B (9B)~\citep{qwen2026qwen35}, Qwen4-35B-A3B (35B)~\citep{qwen2026qwen4}, GLM-4.6V (106B) and GLM-4.6V-Flash (9B)~\citep{hong2025glm45v}, and Gemma-4-31B (31B)~\citep{gemma2026gemma4}. With them the entire stack is open: \texttt{listen} uses Qwen3-Omni-30B-A3B~\citep{xu2025qwen3omni} and \texttt{transcribe} uses Whisper large-v3~\citep{radford2023whisper}.

\paragraph{Protocol.} The main agent is limited to 40 model steps, and token counts include the replicas and the judge. We report means over tasks and, for comparisons between two systems, paired 95\% confidence intervals from a task-level bootstrap (\cref{app:runs}).

\subsection{Main results}
\label{sec:main}

\paragraph{Native models cannot open most inputs.} Even the strongest native models support only 36--38\% of the tasks, and perception accuracy stays between 17\% and 33\% (\cref{tab:main}), with at most 2\% on video and 10\% on audio (\cref{fig:modalityfull}).

\paragraph{Generic tools solve access and leave perception open.} With generic tools, support exceeds 90\% on every GPT backbone. Reading content remains the bottleneck: perception drops from 78.1\% on synthetic tasks to 45.1\% on hard ones with GPT-5.4-mini, and from 99.4\% to 76.4\% with GPT-5.5.

\paragraph{\sys{} closes the perception gap.} \sys{} attains the highest hard-tier perception and the highest answer accuracy on every GPT backbone. With GPT-5.4-mini, hard-tier perception rises by 22.6 points [14, 31], and hard-tier answer accuracy nearly quadruples from 15.6\% to 58.3\%. With GPT-5.5, the hard-tier gains are 12.1 points [5, 19] in perception and 20.8 points [9, 34] in answers, and Sense alone delivers most of them (+8.7 [2, 16] and +18.7 [6, 31]) at almost the same token cost as the tools-only agent. GPT-6.2-sol, the strongest backbone, still rises from 94.8\% to 96.9\% in hard-tier perception and from 87.5\% to 94.8\% in hard-tier answers.

\paragraph{\sys{} surpasses a leading commercial coding agent.} With GPT-6.2-sol, \sys{} leads Claude Code with Claude Opus~5 by 12.5 points [3, 24] in hard-tier perception and by 13.5 points [2, 27] in hard-tier answers, with 147k input tokens per task against 420k (\cref{tab:cc}). With GPT-5.5, Sense alone already matches Claude Code in hard-tier perception (85.1\% against 84.4\%).

\subsection{One harness, ten backbones: from 9B to 552B parameters}
\label{sec:open}

\begin{table*}[t]
\centering
\caption{\textbf{Open-weight backbones from 9B to 552B parameters} on the \bench{} test split (\%). Size: total
parameters, with active parameters of mixture-of-experts models in parentheses. S+M: \sys{} with Sense and Mind. The full
breakdown is in \cref{app:open}. Best value per backbone in~bold.}
\label{tab:open}
\footnotesize
\setlength{\tabcolsep}{2.6pt}
\begin{tabular}{@{}ll rrr>{\columncolor{omnibg}}r @{\hspace{7pt}} rrr>{\columncolor{omnibg}}r @{\hspace{7pt}} rrr>{\columncolor{omnibg}}r@{}}
\toprule
 & & \multicolumn{4}{c}{Perception, all tasks} & \multicolumn{4}{c}{Perception, hard tier} & \multicolumn{4}{c}{Answers, all tasks} \\
\cmidrule(lr){3-6}\cmidrule(lr){7-10}\cmidrule(lr){11-14}
Backbone & Size (active) & Native & Tools & Sense & S+M & Native & Tools & Sense & S+M & Native & Tools & Sense & S+M \\
\midrule
DeepSeek-V4.1-Flash & 552B (16B) & 28.7 & 91.0 & \textbf{92.8} & 92.6 & 17.7 & 71.9 & 79.2 & \textbf{82.3} & 14.3 & 77.4 & \textbf{84.1} & 83.4 \\
Qwen3.5-122B-A10B & 122B (10B) & 21.1 & 68.0 & 69.2 & \textbf{75.0} & 12.5 & 53.1 & 55.2 & \textbf{62.5} & 7.7 & 37.4 & 40.1 & \textbf{50.8} \\
GLM-4.6V & 106B (12B) & 15.6 & 39.0 & 41.6 & \textbf{46.3} & 6.2 & 34.4 & 31.2 & \textbf{39.6} & 6.7 & 16.0 & 11.8 & \textbf{18.0} \\
Qwen4-35B-A3B & 35B (3B) & 20.7 & 75.5 & 77.8 & \textbf{78.6} & 15.3 & 62.2 & 66.3 & \textbf{71.2} & 9.9 & 53.0 & 50.2 & \textbf{57.0} \\
Gemma-4-31B & 31B & 13.0 & 64.9 & 69.1 & \textbf{72.1} & 7.6 & 47.9 & 55.2 & \textbf{56.9} & 5.4 & 32.9 & 38.1 & \textbf{44.9} \\
GLM-4.6V-Flash & 9B & 12.7 & 19.7 & 31.0 & \textbf{31.1} & 7.3 & 24.7 & \textbf{37.5} & \textbf{37.5} & 5.3 & 4.2 & 7.7 & \textbf{10.3} \\
Qwen3.5-9B & 9B & 16.7 & 51.1 & 50.7 & \textbf{52.9} & 12.8 & 39.2 & 43.7 & \textbf{47.6} & 5.8 & 18.1 & 18.9 & \textbf{20.7} \\
\midrule
Average & & 18.3 & 58.5 & 61.7 & \textbf{64.1} & 11.4 & 47.6 & 52.6 & \textbf{56.8} & 7.9 & 34.2 & 35.8 & \textbf{40.7} \\
\bottomrule
\end{tabular}
\end{table*}

\begin{figure*}[t]
\centering
\includegraphics[width=\textwidth]{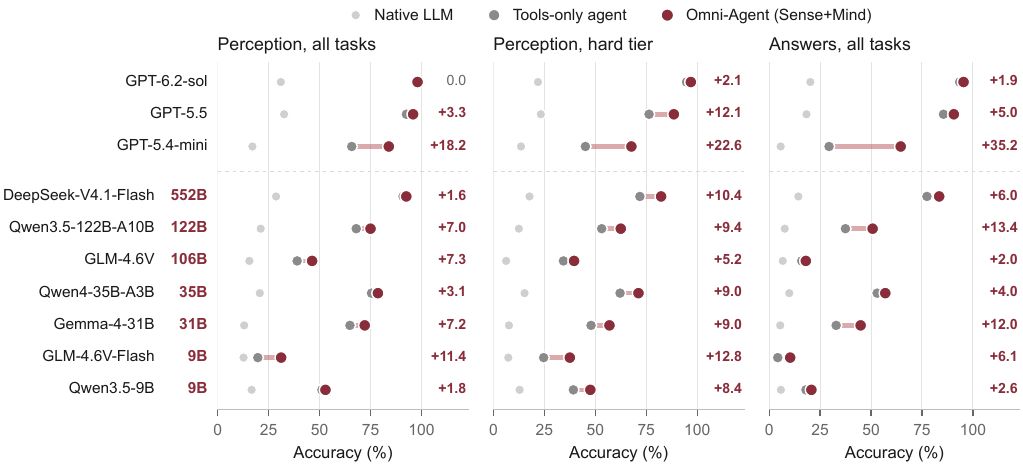}
\caption{\textbf{\sys{} improves all ten backbones.} Accuracy of the native LLM, the tools-only agent and \sys{} (Sense+Mind) with three GPT and seven open-weight backbones; sizes in red give the total parameters of the open-weight models. Numbers at the right of each panel are gains over the tools-only agent in points.}
\label{fig:backbones}
\end{figure*}

We run the same presets, prompts and tools on seven open-weight models from 9B to 552B parameters (\cref{tab:open}, \cref{fig:backbones}; full breakdown in \cref{app:open}).

\paragraph{The gains hold on all ten backbones.} \sys{} raises hard-tier perception and overall answer accuracy on every backbone. The average gain over the tools-only agent is 10.1 points [7, 14] in hard-tier perception, 15.0 points [10, 21] in hard-tier answers, 6.1 points [4, 8] in overall perception and 8.8 points [7, 11] in overall answers. On the open-weight models alone, hard-tier perception rises by 9.2 points [6, 13] and overall answer accuracy by 6.6 points [4, 9].

\paragraph{The gains hold at every scale.} DeepSeek-V4.1-Flash (552B) gains 10.4 points in hard-tier perception and 25.0 points in hard-tier answers. In the middle of the range, Qwen3.5-122B-A10B and Gemma-4-31B gain 13.4 and 12.0 points in overall answers. At 9B, GLM-4.6V-Flash more than doubles its overall answer accuracy, and Qwen3.5-9B gains 8.4 points in hard-tier perception.

\paragraph{\sys{} lifts open-weight models to the level of a GPT-5.5 agent.} With \sys{}, DeepSeek-V4.1-Flash matches the tools-only GPT-5.5 agent in overall perception (92.6\%) and overtakes it on the hard tier, at 82.3\% against 76.4\% in perception and 78.1\% against 66.7\% in answers. Qwen4-35B-A3B, which activates only 3B parameters per token, closes 63\% of its hard-tier perception gap to the same agent.

\paragraph{Both layers contribute.} Averaged over the ten backbones, Sense adds 4.9 points [1, 8] in hard-tier perception and 7.0 points [1, 13] in hard-tier answers over the tools-only agent, and Mind adds a further 5.2 points [3, 7] and 8.0 points [4, 12]. On the open-weight models, where the backbone is its own judge, Mind adds 4.2 points [2, 7] in hard-tier perception and 4.9 points [3, 7] in overall answers over Sense.

\subsection{Where perception fails: results by modality}
\label{sec:modality}

\begin{figure*}[t]
\centering
\includegraphics[width=\textwidth]{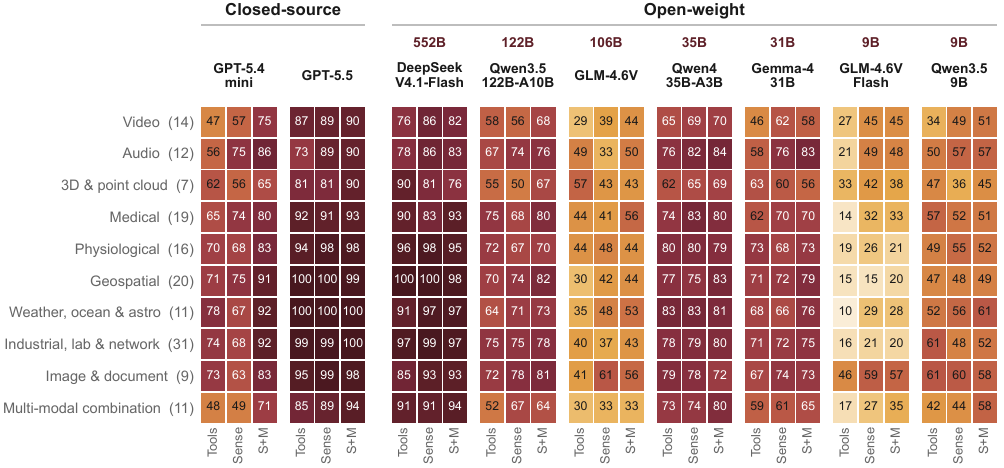}
\caption{\textbf{Perception accuracy by modality group} on the test split (\%) for the tools-only agent (Tools), \sys{} with Sense, and \sys{} with Sense and Mind (S+M). Row labels give the number of test tasks; red labels give the total parameters of open-weight models. \Cref{fig:modalityfull} adds GPT-6.2-sol and the native LLMs.}
\label{fig:modality}
\end{figure*}

\sys{} gains most where content must be seen or heard (\cref{fig:modality}): video, audio and multi-modal combinations improve on all nine backbones of the figure. With GPT-5.4-mini, video rises from 47\% to 75\% and audio from 56\% to 86\%; with GPT-5.5, audio rises from 73\% to 90\%. The open-weight models gain 6 to 18 points on video, 1 to 26 on audio and 3 to 18 on multi-modal combinations. Groups whose content can be read by code, such as geospatial rasters, weather and ocean data, and industrial and laboratory signals, reach 99--100\% for every agent from GPT-5.5 on. GPT-6.2-sol reads at least 90\% in every group with generic tools, and \sys{} raises its weakest group, audio, from 90\% to 97\% (\cref{fig:modalityfull}).

\subsection{Hard content perception and cost}
\label{sec:hard}

\begin{figure*}[t]
\centering
\includegraphics[width=\textwidth]{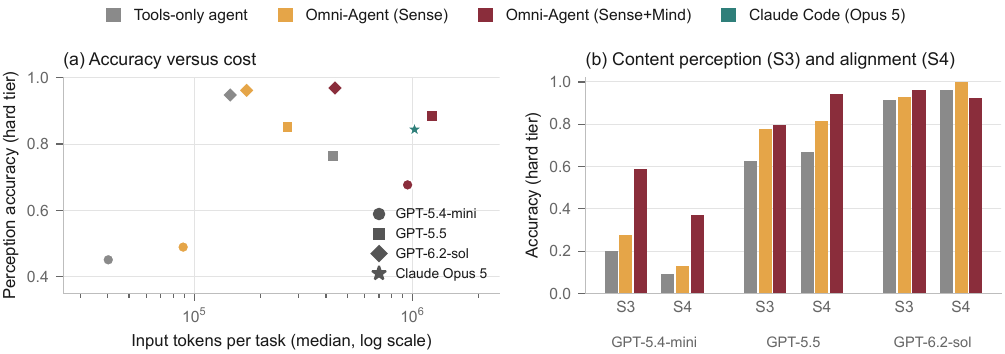}
\caption{\textbf{Hard tier.} (a) Perception accuracy against the median number of input tokens per task (log scale; including replicas and judge). (b) Accuracy on content items (S3) and cross-modal alignment items (S4) of the hard tier.}
\label{fig:hard}
\end{figure*}

The hard-tier gains come from the two item types that require content perception (\cref{fig:hard}b). Content accuracy (S3) rises from 0.20 to 0.59 with GPT-5.4-mini and from 0.63 to 0.79 with GPT-5.5, and alignment accuracy (S4) from 0.09 to 0.37 and from 0.67 to 0.94. On the open-weight models, S3 rises from 0.27 to 0.41 and S4 from 0.25 to 0.33 on average. Sense alone accounts for most of the S3 gain with GPT-5.5 (0.78), because the audio-event timeline, the speaker estimates and the frame-level views supply evidence that generic analysis code does not produce.

Sense is inexpensive, since cards and expert outputs are compact and long signals stay out of the context (\cref{fig:hard}a). On the hard tier with GPT-5.5 it matches Claude Code at a quarter of the tokens (a median of 267k input tokens per task against 1.02M). Mind spends further tokens on replicas and the judge (1.23M with GPT-5.5) and reaches the highest accuracy. We recommend Sense as the default for strong backbones, and Sense with Mind for smaller backbones or when errors are costly.

\subsection{Cross-checking corrects errors that resampling cannot}
\label{sec:mind-exp}

\begin{figure*}[t]
\centering
\includegraphics[width=\textwidth]{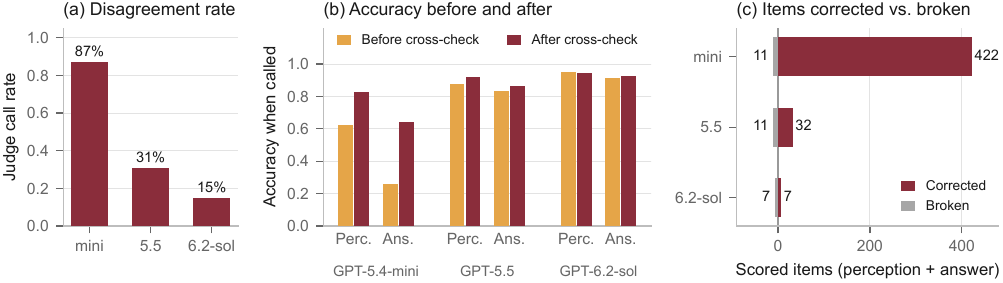}
\caption{\textbf{Effect of Mind} on the test split. (a) How often the replicas disagreed with the main agent and the judge was called. (b) Perception and answer accuracy in those cases before the cross-check (the main agent's first answer) and after it. (c) Scored items (perception and M1--M3) that changed from wrong to right (corrected) or from right to wrong (broken) through the cross-check. With GPT-5.4-mini the judge uses GPT-5.5.}
\label{fig:mind}
\end{figure*}

To isolate Mind, we compare the main agent's first answer, given before the cross-check, with its final answer (\cref{fig:mind}). The judge is called in 87\% of the cases with GPT-5.4-mini, 31\% with GPT-5.5 and 15\% with GPT-6.2-sol, so the effort follows the need. In the cases where it is called with GPT-5.4-mini, perception accuracy rises from 0.63 to 0.83 and answer accuracy from 0.26 to 0.64. The corrections are reliable: the cross-check corrects 422 items and breaks 11 with GPT-5.4-mini, and corrects 32 and breaks 11 with GPT-5.5. With GPT-6.2-sol the first answers are already accurate, and the cross-check preserves that accuracy (7 items corrected, 7 broken).

Resampling does not reproduce this effect. With GPT-5.4-mini, a per-item majority vote over three samples of the tools-only agent raises perception accuracy over all items from 0.63 to 0.66 at about 110k tokens per task, while \sys{} reaches 0.82 at 440k. The errors of a small backbone are strongly correlated across samples, so voting rarely overturns them, whereas the judge measures again on the files.

\section{Conclusion}
\label{sec:conclusion}

We presented \sys{}, an open-source harness that lets an unmodified LLM perceive, understand and reason over files of any modality. Sense obtains evidence that generic code cannot produce, through operators attached to eleven data forms, and Mind settles disagreements by measuring the files again. \sys{} improves hard-tier perception and overall answer accuracy on all ten backbones we evaluate, and with GPT-6.2-sol it surpasses Claude Code with Claude Opus~5 on the hard tier. Future work will distill the cross-check into fewer tokens and extend Sense to streaming inputs.

\bibliographystyle{plainnat}
\setlength{\bibhang}{0pt}
\bibliography{refs}

\begin{thebibliography}{76}
\providecommand{\natexlab}[1]{#1}
\providecommand{\url}[1]{\texttt{#1}}
\expandafter\ifx\csname urlstyle\endcsname\relax
  \providecommand{\doi}[1]{doi: #1}\else
  \providecommand{\doi}{doi: \begingroup \urlstyle{rm}\Url}\fi

\bibitem[{Albuquerque Seismological Laboratory/USGS}(1988)]{asl1988iu}
{Albuquerque Seismological Laboratory/USGS}.
\newblock Global seismograph network ({GSN} - {IRIS/USGS}).
\newblock \url{https://doi.org/10.7914/SN/IU}, 1988.
\newblock Seismic network, FDSN code IU.

\bibitem[Ansari et~al.(2018)Ansari, {Del Greco}, Kearns, Brown, Wilkins,
  Ramamurthy, Weber, May, Sundwall, Layton, et~al.]{ansari2018nexrad}
Steve Ansari, Stephen {Del Greco}, Edward Kearns, Otis Brown, Scott Wilkins,
  Mohan Ramamurthy, Jeff Weber, Ryan May, Jed Sundwall, Jeff Layton, et~al.
\newblock Unlocking the potential of {NEXRAD} data through {NOAA}'s big data
  partnership.
\newblock \emph{Bulletin of the American Meteorological Society}, 99\penalty0
  (1):\penalty0 189--204, 2018.
\newblock \doi{10.1175/BAMS-D-16-0021.1}.

\bibitem[{Anthropic}(2024)]{anthropic2024mcp}
{Anthropic}.
\newblock Introducing the {Model Context Protocol}.
\newblock \url{https://www.anthropic.com/news/model-context-protocol}, November
  2024.
\newblock Specification: \url{https://modelcontextprotocol.io}. Accessed
  2026-12-17.

\bibitem[{Anthropic}(2025)]{anthropic2025claudecode}
{Anthropic}.
\newblock {Claude Code}.
\newblock \url{https://code.claude.com/docs/en/overview}, 2025.
\newblock Released February 2025. Accessed 2026-12-17.

\bibitem[Carletta et~al.(2005)Carletta, Ashby, Bourban, Flynn, Guillemot, Hain,
  Kadlec, Karaiskos, Kraaij, Kronenthal, et~al.]{carletta2005ami}
Jean Carletta, Simone Ashby, Sebastien Bourban, Mike Flynn, Mael Guillemot,
  Thomas Hain, Jaroslav Kadlec, Vasilis Karaiskos, Wessel Kraaij, Melissa
  Kronenthal, et~al.
\newblock The {AMI} meeting corpus: A pre-announcement.
\newblock In Steve Renals and Samy Bengio, editors, \emph{Machine Learning for
  Multimodal Interaction (MLMI 2005)}, volume 3869 of \emph{Lecture Notes in
  Computer Science}, pages 28--39. Springer, 2005.
\newblock \doi{10.1007/11677482_3}.

\bibitem[{Case School of Engineering, Case Western Reserve
  University}(2026)]{cwru_bearing}
{Case School of Engineering, Case Western Reserve University}.
\newblock Bearing data center: Seeded fault test data.
\newblock \url{https://engineering.case.edu/bearingdatacenter}, 2026.
\newblock Accessed 2026-12-17.

\bibitem[Clark et~al.(2013)Clark, Vendt, Smith, Freymann, Kirby, Koppel, Moore,
  Phillips, Maffitt, Pringle, et~al.]{clark2013tcia}
Kenneth Clark, Bruce Vendt, Kirk Smith, John Freymann, Justin Kirby, Paul
  Koppel, Stephen Moore, Stanley Phillips, David Maffitt, Michael Pringle,
  et~al.
\newblock The cancer imaging archive ({TCIA}): Maintaining and operating a
  public information repository.
\newblock \emph{Journal of Digital Imaging}, 26\penalty0 (6):\penalty0
  1045--1057, 2013.
\newblock \doi{10.1007/s10278-013-9622-7}.

\bibitem[{DeepSeek-AI}(2026{\natexlab{a}})]{deepseek2026harness}
{DeepSeek-AI}.
\newblock {DeepSeek Harness}: Everything is a plugin.
\newblock \url{https://github.com/deepseek-ai/deepseek-harness},
  2026{\natexlab{a}}.
\newblock Developer preview. Accessed 2026-12-17.

\bibitem[{DeepSeek-AI}(2026{\natexlab{b}})]{deepseek2026v41flash}
{DeepSeek-AI}.
\newblock {DeepSeek-V4.1-Flash}: Pushing the limits of {KV} cache compression.
\newblock \url{https://huggingface.co/deepseek-ai/DeepSeek-V4.1-Flash-1214},
  2026{\natexlab{b}}.
\newblock Technical report.

\bibitem[Desplanques et~al.(2020)Desplanques, Thienpondt, and
  Demuynck]{desplanques2020ecapa}
Brecht Desplanques, Jenthe Thienpondt, and Kris Demuynck.
\newblock {ECAPA-TDNN}: Emphasized channel attention, propagation and
  aggregation in {TDNN} based speaker verification.
\newblock In \emph{Proceedings of Interspeech 2020}, pages 3830--3834, 2020.
\newblock \doi{10.21437/Interspeech.2020-2650}.

\bibitem[Drusch et~al.(2012)Drusch, {Del Bello}, Carlier, Colin, Fernandez,
  Gascon, Hoersch, Isola, Laberinti, Martimort, et~al.]{drusch2012sentinel2}
M.~Drusch, U.~{Del Bello}, S.~Carlier, O.~Colin, V.~Fernandez, F.~Gascon,
  B.~Hoersch, C.~Isola, P.~Laberinti, P.~Martimort, et~al.
\newblock {Sentinel-2}: {ESA}'s optical high-resolution mission for {GMES}
  operational services.
\newblock \emph{Remote Sensing of Environment}, 120:\penalty0 25--36, 2012.
\newblock \doi{10.1016/j.rse.2011.11.026}.

\bibitem[Du et~al.(2024)Du, Li, Torralba, Tenenbaum, and
  Mordatch]{du2024debate}
Yilun Du, Shuang Li, Antonio Torralba, Joshua~B. Tenenbaum, and Igor Mordatch.
\newblock Improving factuality and reasoning in language models through
  multiagent debate.
\newblock In \emph{Proceedings of the 41st International Conference on Machine
  Learning (ICML)}, volume 235 of \emph{Proceedings of Machine Learning
  Research}, pages 11733--11763. PMLR, 2024.

\bibitem[Fei et~al.(2024)Fei, Wu, Zhang, Chua, and Yan]{fei2024vitron}
Hao Fei, Shengqiong Wu, Hanwang Zhang, Tat-Seng Chua, and Shuicheng Yan.
\newblock {Vitron}: A unified pixel-level vision {LLM} for understanding,
  generating, segmenting, editing.
\newblock In \emph{Advances in Neural Information Processing Systems
  (NeurIPS)}, volume~37, 2024.

\bibitem[Fu et~al.(2025)Fu, Dai, Luo, Li, Ren, Zhang, Wang, Zhou, Shen, Zhang,
  et~al.]{fu2025videomme}
Chaoyou Fu, Yuhan Dai, Yongdong Luo, Lei Li, Shuhuai Ren, Renrui Zhang, Zihan
  Wang, Chenyu Zhou, Yunhang Shen, Mengdan Zhang, et~al.
\newblock {Video-MME}: The first-ever comprehensive evaluation benchmark of
  multi-modal {LLMs} in video analysis.
\newblock In \emph{Proceedings of the IEEE/CVF Conference on Computer Vision
  and Pattern Recognition (CVPR)}, pages 24108--24118, 2025.
\newblock \doi{10.1109/CVPR52734.2025.02245}.

\bibitem[Geiger et~al.(2012)Geiger, Lenz, and Urtasun]{geiger2012kitti}
Andreas Geiger, Philip Lenz, and Raquel Urtasun.
\newblock Are we ready for autonomous driving? {The KITTI} vision benchmark
  suite.
\newblock In \emph{IEEE Conference on Computer Vision and Pattern Recognition
  (CVPR)}, pages 3354--3361, 2012.
\newblock \doi{10.1109/CVPR.2012.6248074}.

\bibitem[{Gemini Team} et~al.(2024){Gemini Team}, Georgiev, Lei, Burnell, Bai,
  Gulati, Tanzer, Vincent, Pan, Wang, et~al.]{gemini2024gemini15}
{Gemini Team}, Petko Georgiev, Ving~Ian Lei, Ryan Burnell, Libin Bai, Anmol
  Gulati, Garrett Tanzer, Damien Vincent, Zhufeng Pan, Shibo Wang, et~al.
\newblock {Gemini 1.5}: Unlocking multimodal understanding across millions of
  tokens of context.
\newblock \emph{arXiv preprint arXiv:2403.05530}, 2024.

\bibitem[{Gemma Team}(2026)]{gemma2026gemma4}
{Gemma Team}.
\newblock {Gemma 4} technical report.
\newblock \emph{arXiv preprint arXiv:2607.02770}, 2026.

\bibitem[Gemmeke et~al.(2017)Gemmeke, Ellis, Freedman, Jansen, Lawrence, Moore,
  Plakal, and Ritter]{gemmeke2017audioset}
Jort~F. Gemmeke, Daniel P.~W. Ellis, Dylan Freedman, Aren Jansen, Wade
  Lawrence, R.~Channing Moore, Manoj Plakal, and Marvin Ritter.
\newblock Audio set: An ontology and human-labeled dataset for audio events.
\newblock In \emph{IEEE International Conference on Acoustics, Speech and
  Signal Processing (ICASSP)}, pages 776--780, 2017.
\newblock \doi{10.1109/ICASSP.2017.7952261}.

\bibitem[Girdhar et~al.(2023)Girdhar, El-Nouby, Liu, Singh, Alwala, Joulin, and
  Misra]{girdhar2023imagebind}
Rohit Girdhar, Alaaeldin El-Nouby, Zhuang Liu, Mannat Singh, Kalyan~Vasudev
  Alwala, Armand Joulin, and Ishan Misra.
\newblock {ImageBind}: One embedding space to bind them all.
\newblock In \emph{Proceedings of the IEEE/CVF Conference on Computer Vision
  and Pattern Recognition (CVPR)}, pages 15180--15190, 2023.
\newblock \doi{10.1109/CVPR52729.2023.01457}.

\bibitem[{GLM-V Team} et~al.(2025){GLM-V Team}, Hong, Yu, Gu, Wang,
  et~al.]{hong2025glm45v}
{GLM-V Team}, Wenyi Hong, Wenmeng Yu, Xiaotao Gu, Guo Wang, et~al.
\newblock {GLM-4.5V} and {GLM-4.1V-Thinking}: Towards versatile multimodal
  reasoning with scalable reinforcement learning.
\newblock \emph{arXiv preprint arXiv:2507.01006}, 2025.

\bibitem[Goldberger et~al.(2000)Goldberger, Amaral, Glass, Hausdorff, Ivanov,
  Mark, Mietus, Moody, Peng, and Stanley]{goldberger2000physionet}
Ary~L. Goldberger, Luis A.~N. Amaral, Leon Glass, Jeffrey~M. Hausdorff,
  Plamen~Ch. Ivanov, Roger~G. Mark, Joseph~E. Mietus, George~B. Moody,
  Chung-Kang Peng, and H.~Eugene Stanley.
\newblock {PhysioBank}, {PhysioToolkit}, and {PhysioNet}: Components of a new
  research resource for complex physiologic signals.
\newblock \emph{Circulation}, 101\penalty0 (23):\penalty0 e215--e220, 2000.
\newblock \doi{10.1161/01.CIR.101.23.e215}.

\bibitem[Gong et~al.(2021)Gong, Chung, and Glass]{gong2021ast}
Yuan Gong, Yu-An Chung, and James Glass.
\newblock {AST}: Audio spectrogram transformer.
\newblock In \emph{Proceedings of Interspeech 2021}, pages 571--575, 2021.
\newblock \doi{10.21437/Interspeech.2021-698}.

\bibitem[Gupta and Kembhavi(2023)]{gupta2023visprog}
Tanmay Gupta and Aniruddha Kembhavi.
\newblock Visual programming: Compositional visual reasoning without training.
\newblock In \emph{Proceedings of the IEEE/CVF Conference on Computer Vision
  and Pattern Recognition (CVPR)}, pages 14953--14962, 2023.
\newblock \doi{10.1109/CVPR52729.2023.01436}.

\bibitem[Han et~al.(2024)Han, Gong, Zhang, Wang, Zhang, Lin, Qiao, Gao, and
  Yue]{han2024onellm}
Jiaming Han, Kaixiong Gong, Yiyuan Zhang, Jiaqi Wang, Kaipeng Zhang, Dahua Lin,
  Yu~Qiao, Peng Gao, and Xiangyu Yue.
\newblock {OneLLM}: One framework to align all modalities with language.
\newblock In \emph{Proceedings of the IEEE/CVF Conference on Computer Vision
  and Pattern Recognition (CVPR)}, pages 26584--26595, 2024.

\bibitem[Huang et~al.(2024)Huang, Li, Yang, Shi, Chang, Ye, Wu, Hong, Huang,
  Liu, et~al.]{huang2024audiogpt}
Rongjie Huang, Mingze Li, Dongchao Yang, Jiatong Shi, Xuankai Chang, Zhenhui
  Ye, Yuning Wu, Zhiqing Hong, Jiawei Huang, Jinglin Liu, et~al.
\newblock {AudioGPT}: Understanding and generating speech, music, sound, and
  talking head.
\newblock In \emph{Proceedings of the AAAI Conference on Artificial
  Intelligence}, volume~38, pages 23802--23804, 2024.
\newblock \doi{10.1609/aaai.v38i21.30570}.

\bibitem[Hurst et~al.(2024)Hurst, Lerer, Goucher, Perelman, Ramesh, Clark,
  Ostrow, Welihinda, Hayes, Radford, et~al.]{hurst2024gpt4o}
Aaron Hurst, Adam Lerer, Adam~P. Goucher, Adam Perelman, Aditya Ramesh, Aidan
  Clark, AJ~Ostrow, Akila Welihinda, Alan Hayes, Alec Radford, et~al.
\newblock {GPT-4o} system card.
\newblock \emph{arXiv preprint arXiv:2410.21276}, 2024.

\bibitem[Jocher et~al.(2023)Jocher, Chaurasia, and Qiu]{jocher2023yolov8}
Glenn Jocher, Ayush Chaurasia, and Jing Qiu.
\newblock {Ultralytics YOLOv8}.
\newblock \url{https://github.com/ultralytics/ultralytics}, 2023.
\newblock Version 8.0.0, AGPL-3.0 license.

\bibitem[Kominek and Black(2004)]{kominek2004arctic}
John Kominek and Alan~W. Black.
\newblock The {CMU Arctic} speech databases.
\newblock In \emph{5th ISCA Workshop on Speech Synthesis (SSW 5)}, pages
  223--224, 2004.

\bibitem[Kwon et~al.(2023)Kwon, Li, Zhuang, Sheng, Zheng, Yu, Gonzalez, Zhang,
  and Stoica]{kwon2023vllm}
Woosuk Kwon, Zhuohan Li, Siyuan Zhuang, Ying Sheng, Lianmin Zheng, Cody~Hao Yu,
  Joseph~E. Gonzalez, Hao Zhang, and Ion Stoica.
\newblock Efficient memory management for large language model serving with
  {PagedAttention}.
\newblock In \emph{Proceedings of the 29th Symposium on Operating Systems
  Principles (SOSP)}, pages 611--626, 2023.
\newblock \doi{10.1145/3600006.3613165}.

\bibitem[Li et~al.(2026{\natexlab{a}})Li, Jiao, Jin, Li, Wang, Wang, Dong, Jin,
  Wang, Lu, et~al.]{li2026omnigaia}
Xiaoxi Li, Wenxiang Jiao, Jiarui Jin, Haoxuan Li, Hao Wang, Shijian Wang,
  Guanting Dong, Jiajie Jin, Yinuo Wang, Yuan Lu, et~al.
\newblock {OmniGAIA}: Towards native omni-modal {AI} agents.
\newblock \emph{arXiv preprint arXiv:2602.22897}, 2026{\natexlab{a}}.

\bibitem[Li et~al.(2026{\natexlab{b}})Li, Hao, Wu, Fei, Lee, and
  Hsu]{li2026omniio}
Yanlin Li, Mingyang Hao, Shengqiong Wu, Hao Fei, Mong-Li Lee, and Wynne Hsu.
\newblock {Omni-IO Skills}: Harnessing your agent omni-native.
\newblock \emph{arXiv preprint arXiv:2609.31847}, 2026{\natexlab{b}}.

\bibitem[Li et~al.(2025)Li, Ma, Zhang, Yuan, Zhu, Guo, Liang, Liu, Wang, Yang,
  et~al.]{li2024omnibench}
Yizhi Li, Yinghao Ma, Ge~Zhang, Ruibin Yuan, Kang Zhu, Hangyu Guo, Yiming
  Liang, Jiaheng Liu, Zekun Wang, Jian Yang, et~al.
\newblock {OmniBench}: Towards the future of universal omni-language models.
\newblock In \emph{Advances in Neural Information Processing Systems (NeurIPS),
  Datasets and Benchmarks Track}, volume~38, 2025.
\newblock arXiv:2409.15272.

\bibitem[Lin et~al.(2025)Lin, Shi, Geng, Zhao, Wang, and
  Singh]{lin2025agentomni}
Huawei Lin, Yunzhi Shi, Tong Geng, Weijie Zhao, Wei Wang, and Ravender~Pal
  Singh.
\newblock {Agent-Omni}: Test-time multimodal reasoning via model coordination
  for understanding anything.
\newblock \emph{arXiv preprint arXiv:2511.02834}, 2025.

\bibitem[Lin et~al.(2014)Lin, Maire, Belongie, Hays, Perona, Ramanan,
  Doll{\'a}r, and Zitnick]{lin2014coco}
Tsung-Yi Lin, Michael Maire, Serge Belongie, James Hays, Pietro Perona, Deva
  Ramanan, Piotr Doll{\'a}r, and C.~Lawrence Zitnick.
\newblock {Microsoft COCO}: Common objects in context.
\newblock In \emph{European Conference on Computer Vision (ECCV)}, Lecture
  Notes in Computer Science, pages 740--755. Springer, 2014.
\newblock \doi{10.1007/978-3-319-10602-1_48}.

\bibitem[Liu et~al.(2024)Liu, Yu, Zhang, Xu, Lei, Lai, Gu, Ding, Men, Yang,
  et~al.]{liu2024agentbench}
Xiao Liu, Hao Yu, Hanchen Zhang, Yifan Xu, Xuanyu Lei, Hanyu Lai, Yu~Gu,
  Hangliang Ding, Kaiwen Men, Kejuan Yang, et~al.
\newblock {AgentBench}: Evaluating {LLMs} as agents.
\newblock In \emph{International Conference on Learning Representations
  (ICLR)}, 2024.

\bibitem[Liu et~al.(2026)Liu, Dong, Tan, Qu, Yin, and Si]{liu2026tobench}
Zhiqiang Liu, Wenhui Dong, Yilang Tan, Yuwen Qu, Haochen Yin, and Chenyang Si.
\newblock {TOBench}: A task-oriented omni-modal benchmark for real-world
  tool-using agents.
\newblock \emph{arXiv preprint arXiv:2605.16909}, 2026.

\bibitem[Lu et~al.(2026)Lu, Wang, Ma, Dong, Zhang, Wang, and Fu]{lu2026muse}
Jianglin Lu, Hailing Wang, Xu~Ma, Qihua Dong, Mingyuan Zhang, Yizhou Wang, and
  Yun Fu.
\newblock {MUSE}: A unified agentic harness for {MLLMs}.
\newblock \emph{arXiv preprint arXiv:2606.03005}, 2026.

\bibitem[Lu et~al.(2023)Lu, Peng, Cheng, Galley, Chang, Wu, Zhu, and
  Gao]{lu2023chameleon}
Pan Lu, Baolin Peng, Hao Cheng, Michel Galley, Kai-Wei Chang, Ying~Nian Wu,
  Song-Chun Zhu, and Jianfeng Gao.
\newblock {Chameleon}: Plug-and-play compositional reasoning with large
  language models.
\newblock In \emph{Advances in Neural Information Processing Systems
  (NeurIPS)}, volume~36, 2023.

\bibitem[Ma et~al.(2026)Ma, Zhu, Zhong, Zhu, Wang, Shi, Mei, Yang, and
  Hoi]{ma2026omnidecision}
Ming Ma, Yi~Zhu, Yiran Zhong, Feida Zhu, Yuhao Wang, Junhan Shi, Lingrui Mei,
  Tianming Yang, and Steven Hoi.
\newblock {Omni-Decision}: Evidence-ledger planning for omni-modal agents.
\newblock \emph{arXiv preprint arXiv:2607.11433}, 2026.

\bibitem[Mialon et~al.(2024)Mialon, Fourrier, Wolf, LeCun, and
  Scialom]{mialon2024gaia}
Gr{\'e}goire Mialon, Cl{\'e}mentine Fourrier, Thomas Wolf, Yann LeCun, and
  Thomas Scialom.
\newblock {GAIA}: a benchmark for general {AI} assistants.
\newblock In \emph{International Conference on Learning Representations
  (ICLR)}, 2024.

\bibitem[Moody and Mark(2001)]{moody2001mitbih}
George~B. Moody and Roger~G. Mark.
\newblock The impact of the {MIT-BIH} arrhythmia database.
\newblock \emph{IEEE Engineering in Medicine and Biology Magazine}, 20\penalty0
  (3):\penalty0 45--50, 2001.
\newblock \doi{10.1109/51.932724}.

\bibitem[{NSF National Geophysical Facility}(2026)]{iris_fdsn}
{NSF National Geophysical Facility}.
\newblock {FDSN} web services: dataselect, version 1.
\newblock \url{https://service.iris.edu/fdsnws/dataselect/1/}, 2026.
\newblock Formerly the IRIS DMC service; now served from
  service.earthscope.org. Time series in miniSEED. Accessed 2026-12-17.

\bibitem[{OpenAI}(2025)]{openai2025codex}
{OpenAI}.
\newblock {Codex CLI}: Coding agent that runs in your terminal.
\newblock \url{https://github.com/openai/codex}, 2025.
\newblock Accessed 2026-12-17.

\bibitem[Panayotov et~al.(2015)Panayotov, Chen, Povey, and
  Khudanpur]{panayotov2015librispeech}
Vassil Panayotov, Guoguo Chen, Daniel Povey, and Sanjeev Khudanpur.
\newblock {LibriSpeech}: An {ASR} corpus based on public domain audio books.
\newblock In \emph{IEEE International Conference on Acoustics, Speech and
  Signal Processing (ICASSP)}, pages 5206--5210, 2015.
\newblock \doi{10.1109/ICASSP.2015.7178964}.

\bibitem[Patel et~al.(2026)Patel, Hupkes, and Strader]{patel2026modality}
Rohit Patel, Dieuwke Hupkes, and Sloan Strader.
\newblock Modality maturity index: A benchmark for assessing multimodal
  capabilities of omni models.
\newblock \emph{arXiv preprint arXiv:2608.26317}, 2026.

\bibitem[Piczak(2015)]{piczak2015esc50}
Karol~J. Piczak.
\newblock {ESC}: Dataset for environmental sound classification.
\newblock In \emph{Proceedings of the 23rd ACM International Conference on
  Multimedia (MM)}, pages 1015--1018. ACM, 2015.
\newblock \doi{10.1145/2733373.2806390}.

\bibitem[{Qwen Team}(2026{\natexlab{a}})]{qwen2026qwen35}
{Qwen Team}.
\newblock {Qwen3.5}: Towards native multimodal agents.
\newblock \url{https://qwen.ai/blog?id=qwen3.5}, February 2026{\natexlab{a}}.

\bibitem[{Qwen Team}(2026{\natexlab{b}})]{qwen2026qwen4}
{Qwen Team}.
\newblock {Qwen4-35B-A3B}.
\newblock \url{https://huggingface.co/Qwen/Qwen4-35B-A3B}, December
  2026{\natexlab{b}}.

\bibitem[Radford et~al.(2023)Radford, Kim, Xu, Brockman, McLeavey, and
  Sutskever]{radford2023whisper}
Alec Radford, Jong~Wook Kim, Tao Xu, Greg Brockman, Christine McLeavey, and
  Ilya Sutskever.
\newblock Robust speech recognition via large-scale weak supervision.
\newblock In \emph{Proceedings of the 40th International Conference on Machine
  Learning (ICML)}, volume 202 of \emph{Proceedings of Machine Learning
  Research}, pages 28492--28518. PMLR, 2023.

\bibitem[Ravanelli et~al.(2021)Ravanelli, Parcollet, Plantinga, Rouhe, Cornell,
  Lugosch, Subakan, Dawalatabad, Heba, Zhong, et~al.]{ravanelli2021speechbrain}
Mirco Ravanelli, Titouan Parcollet, Peter Plantinga, Aku Rouhe, Samuele
  Cornell, Loren Lugosch, Cem Subakan, Nauman Dawalatabad, Abdelwahab Heba,
  Jianyuan Zhong, et~al.
\newblock {SpeechBrain}: A general-purpose speech toolkit.
\newblock \emph{arXiv preprint arXiv:2106.04624}, 2021.

\bibitem[Sakshi et~al.(2025)Sakshi, Tyagi, Kumar, Seth, Selvakumar, Nieto,
  Duraiswami, Ghosh, and Manocha]{sakshi2025mmau}
S~Sakshi, Utkarsh Tyagi, Sonal Kumar, Ashish Seth, Ramaneswaran Selvakumar,
  Oriol Nieto, Ramani Duraiswami, Sreyan Ghosh, and Dinesh Manocha.
\newblock {MMAU}: A massive multi-task audio understanding and reasoning
  benchmark.
\newblock In \emph{International Conference on Learning Representations
  (ICLR)}, 2025.

\bibitem[Schick et~al.(2023)Schick, Dwivedi-Yu, Dess{\`\i}, Raileanu, Lomeli,
  Hambro, Zettlemoyer, Cancedda, and Scialom]{schick2023toolformer}
Timo Schick, Jane Dwivedi-Yu, Roberto Dess{\`\i}, Roberta Raileanu, Maria
  Lomeli, Eric Hambro, Luke Zettlemoyer, Nicola Cancedda, and Thomas Scialom.
\newblock {Toolformer}: Language models can teach themselves to use tools.
\newblock In \emph{Advances in Neural Information Processing Systems
  (NeurIPS)}, volume~36, 2023.

\bibitem[Schmit et~al.(2017)Schmit, Griffith, Gunshor, Daniels, Goodman, and
  Lebair]{schmit2017goesr}
Timothy~J. Schmit, Paul Griffith, Mathew~M. Gunshor, Jaime~M. Daniels,
  Steven~J. Goodman, and William~J. Lebair.
\newblock A closer look at the {ABI} on the {GOES-R} series.
\newblock \emph{Bulletin of the American Meteorological Society}, 98\penalty0
  (4):\penalty0 681--698, 2017.
\newblock \doi{10.1175/BAMS-D-15-00230.1}.

\bibitem[Shen et~al.(2023)Shen, Song, Tan, Li, Lu, and
  Zhuang]{shen2023hugginggpt}
Yongliang Shen, Kaitao Song, Xu~Tan, Dongsheng Li, Weiming Lu, and Yueting
  Zhuang.
\newblock {HuggingGPT}: Solving {AI} tasks with {ChatGPT} and its friends in
  {Hugging Face}.
\newblock In \emph{Advances in Neural Information Processing Systems
  (NeurIPS)}, volume~36, 2023.

\bibitem[Smith(2007)]{smith2007tesseract}
Ray Smith.
\newblock An overview of the {Tesseract} {OCR} engine.
\newblock In \emph{Ninth International Conference on Document Analysis and
  Recognition (ICDAR 2007)}, volume~2, pages 629--633, 2007.
\newblock \doi{10.1109/ICDAR.2007.4376991}.

\bibitem[Smith and Randall(2015)]{smith2015cwru}
Wade~A. Smith and Robert~B. Randall.
\newblock Rolling element bearing diagnostics using the {Case Western Reserve
  University} data: A benchmark study.
\newblock \emph{Mechanical Systems and Signal Processing}, 64--65:\penalty0
  100--131, 2015.
\newblock \doi{10.1016/j.ymssp.2015.04.021}.

\bibitem[Sur{\'\i}s et~al.(2023)Sur{\'\i}s, Menon, and
  Vondrick]{suris2023vipergpt}
D{\'\i}dac Sur{\'\i}s, Sachit Menon, and Carl Vondrick.
\newblock {ViperGPT}: Visual inference via {Python} execution for reasoning.
\newblock In \emph{Proceedings of the IEEE/CVF International Conference on
  Computer Vision (ICCV)}, pages 11854--11864, 2023.
\newblock \doi{10.1109/ICCV51070.2023.01092}.

\bibitem[Tao et~al.(2025)Tao, Du, Yu, Wang, Liu, and Wang]{tao2025omniagent}
Keda Tao, Wenjie Du, Bohan Yu, Weiqiang Wang, Jian Liu, and Huan Wang.
\newblock Active perception agent for omnimodal audio-video understanding.
\newblock \emph{arXiv preprint arXiv:2512.23646}, 2025.

\bibitem[Wang et~al.(2024{\natexlab{a}})Wang, Zhang, Zohar, and
  Yeung-Levy]{wang2024videoagent}
Xiaohan Wang, Yuhui Zhang, Orr Zohar, and Serena Yeung-Levy.
\newblock {VideoAgent}: Long-form video understanding with large language model
  as agent.
\newblock In \emph{European Conference on Computer Vision (ECCV)}, Lecture
  Notes in Computer Science, pages 58--76. Springer, 2024{\natexlab{a}}.
\newblock \doi{10.1007/978-3-031-72989-8_4}.

\bibitem[Wang et~al.(2024{\natexlab{b}})Wang, Chen, Yuan, Zhang, Li, Peng, and
  Ji]{wang2024codeact}
Xingyao Wang, Yangyi Chen, Lifan Yuan, Yizhe Zhang, Yunzhu Li, Hao Peng, and
  Heng Ji.
\newblock Executable code actions elicit better {LLM} agents.
\newblock In \emph{Proceedings of the 41st International Conference on Machine
  Learning (ICML)}, volume 235 of \emph{Proceedings of Machine Learning
  Research}, pages 50208--50232. PMLR, 2024{\natexlab{b}}.

\bibitem[Wang et~al.(2025)Wang, Li, Song, Xu, Tang, Zhuge, Pan, Song, Li,
  Singh, et~al.]{wang2025openhands}
Xingyao Wang, Boxuan Li, Yufan Song, Frank~F. Xu, Xiangru Tang, Mingchen Zhuge,
  Jiayi Pan, Yueqi Song, Bowen Li, Jaskirat Singh, et~al.
\newblock {OpenHands}: An open platform for {AI} software developers as
  generalist agents.
\newblock In \emph{International Conference on Learning Representations
  (ICLR)}, 2025.

\bibitem[Wang et~al.(2023)Wang, Wei, Schuurmans, Le, Chi, Narang, Chowdhery,
  and Zhou]{wang2023selfconsistency}
Xuezhi Wang, Jason Wei, Dale Schuurmans, Quoc~V. Le, Ed~H. Chi, Sharan Narang,
  Aakanksha Chowdhery, and Denny Zhou.
\newblock Self-consistency improves chain of thought reasoning in language
  models.
\newblock In \emph{International Conference on Learning Representations
  (ICLR)}, 2023.

\bibitem[Wu et~al.(2023)Wu, Yin, Qi, Wang, Tang, and Duan]{wu2023visualchatgpt}
Chenfei Wu, Shengming Yin, Weizhen Qi, Xiaodong Wang, Zecheng Tang, and Nan
  Duan.
\newblock {Visual ChatGPT}: Talking, drawing and editing with visual foundation
  models.
\newblock \emph{arXiv preprint arXiv:2303.04671}, 2023.

\bibitem[Wu et~al.(2024)Wu, Fei, Qu, Ji, and Chua]{wu2024nextgpt}
Shengqiong Wu, Hao Fei, Leigang Qu, Wei Ji, and Tat-Seng Chua.
\newblock {NExT-GPT}: Any-to-any multimodal {LLM}.
\newblock In \emph{Proceedings of the 41st International Conference on Machine
  Learning (ICML)}, volume 235 of \emph{Proceedings of Machine Learning
  Research}, pages 53366--53397. PMLR, 2024.

\bibitem[Wu et~al.(2015)Wu, Song, Khosla, Yu, Zhang, Tang, and
  Xiao]{wu2015modelnet}
Zhirong Wu, Shuran Song, Aditya Khosla, Fisher Yu, Linguang Zhang, Xiaoou Tang,
  and Jianxiong Xiao.
\newblock {3D ShapeNets}: A deep representation for volumetric shapes.
\newblock In \emph{IEEE Conference on Computer Vision and Pattern Recognition
  (CVPR)}, pages 1912--1920, 2015.
\newblock \doi{10.1109/CVPR.2015.7298801}.

\bibitem[Xing et~al.(2026)Xing, Xu, Wang, He, Ma, Yang, Chu, Xu, Lin, Fu, and
  Heng]{xing2026omniagent}
Zhenghao Xing, Ruiyang Xu, Yuxuan Wang, Jinzheng He, Ziyang Ma, Qize Yang,
  Yunfei Chu, Jin Xu, Junyang Lin, Chi-Wing Fu, and Pheng-Ann Heng.
\newblock Native active perception as reasoning for omni-modal understanding.
\newblock In \emph{Proceedings of the 43rd International Conference on Machine
  Learning (ICML)}, volume 306 of \emph{Proceedings of Machine Learning
  Research}, pages 140133--140152. PMLR, 2026.

\bibitem[Xu et~al.(2025{\natexlab{a}})Xu, Guo, He, Hu, He, Bai, Chen, Wang,
  Fan, Dang, et~al.]{xu2025qwen25omni}
Jin Xu, Zhifang Guo, Jinzheng He, Hangrui Hu, Ting He, Shuai Bai, Keqin Chen,
  Jialin Wang, Yang Fan, Kai Dang, et~al.
\newblock {Qwen2.5-Omni} technical report.
\newblock \emph{arXiv preprint arXiv:2503.20215}, 2025{\natexlab{a}}.

\bibitem[Xu et~al.(2025{\natexlab{b}})Xu, Guo, Hu, Chu, Wang, He, Wang, Shi,
  He, Zhu, et~al.]{xu2025qwen3omni}
Jin Xu, Zhifang Guo, Hangrui Hu, Yunfei Chu, Xiong Wang, Jinzheng He, Yuxuan
  Wang, Xian Shi, Ting He, Xinfa Zhu, et~al.
\newblock {Qwen3-Omni} technical report.
\newblock \emph{arXiv preprint arXiv:2509.17765}, 2025{\natexlab{b}}.

\bibitem[Yang et~al.(2024)Yang, Jimenez, Wettig, Lieret, Yao, Narasimhan, and
  Press]{yang2024sweagent}
John Yang, Carlos~E. Jimenez, Alexander Wettig, Kilian Lieret, Shunyu Yao,
  Karthik Narasimhan, and Ofir Press.
\newblock {SWE-agent}: Agent-computer interfaces enable automated software
  engineering.
\newblock In \emph{Advances in Neural Information Processing Systems
  (NeurIPS)}, volume~37, 2024.

\bibitem[Yang et~al.(2023)Yang, Li, Wang, Lin, Azarnasab, Ahmed, Liu, Liu,
  Zeng, and Wang]{yang2023mmreact}
Zhengyuan Yang, Linjie Li, Jianfeng Wang, Kevin Lin, Ehsan Azarnasab, Faisal
  Ahmed, Zicheng Liu, Ce~Liu, Michael Zeng, and Lijuan Wang.
\newblock {MM-REACT}: Prompting {ChatGPT} for multimodal reasoning and action.
\newblock \emph{arXiv preprint arXiv:2303.11381}, 2023.

\bibitem[Yao et~al.(2023)Yao, Zhao, Yu, Du, Shafran, Narasimhan, and
  Cao]{yao2023react}
Shunyu Yao, Jeffrey Zhao, Dian Yu, Nan Du, Izhak Shafran, Karthik Narasimhan,
  and Yuan Cao.
\newblock {ReAct}: Synergizing reasoning and acting in language models.
\newblock In \emph{International Conference on Learning Representations
  (ICLR)}, 2023.

\bibitem[Yue et~al.(2024)Yue, Ni, Zhang, Zheng, Liu, Zhang, Stevens, Jiang,
  Ren, Sun, et~al.]{yue2024mmmu}
Xiang Yue, Yuansheng Ni, Kai Zhang, Tianyu Zheng, Ruoqi Liu, Ge~Zhang, Samuel
  Stevens, Dongfu Jiang, Weiming Ren, Yuxuan Sun, et~al.
\newblock {MMMU}: A massive multi-discipline multimodal understanding and
  reasoning benchmark for expert {AGI}.
\newblock In \emph{Proceedings of the IEEE/CVF Conference on Computer Vision
  and Pattern Recognition (CVPR)}, pages 9556--9567, 2024.
\newblock \doi{10.1109/CVPR52733.2024.00913}.

\bibitem[Zhan et~al.(2024)Zhan, Dai, Ye, Zhou, Zhang, Liu, Zhang, Yuan, Zhang,
  Li, et~al.]{zhan2024anygpt}
Jun Zhan, Junqi Dai, Jiasheng Ye, Yunhua Zhou, Dong Zhang, Zhigeng Liu, Xin
  Zhang, Ruibin Yuan, Ge~Zhang, Linyang Li, et~al.
\newblock {AnyGPT}: Unified multimodal {LLM} with discrete sequence modeling.
\newblock In \emph{Proceedings of the 62nd Annual Meeting of the Association
  for Computational Linguistics (Volume 1: Long Papers)}, pages 9637--9662,
  Bangkok, Thailand, 2024. Association for Computational Linguistics.
\newblock \doi{10.18653/v1/2024.acl-long.521}.

\bibitem[Zhang et~al.(2022)Zhang, Sun, Jiang, Yu, Weng, Yuan, Luo, Liu, and
  Wang]{zhang2022bytetrack}
Yifu Zhang, Peize Sun, Yi~Jiang, Dongdong Yu, Fucheng Weng, Zehuan Yuan, Ping
  Luo, Wenyu Liu, and Xinggang Wang.
\newblock {ByteTrack}: Multi-object tracking by associating every detection
  box.
\newblock In \emph{European Conference on Computer Vision (ECCV)}, Lecture
  Notes in Computer Science, pages 1--21. Springer, 2022.
\newblock \doi{10.1007/978-3-031-20047-2_1}.

\bibitem[Zhang et~al.(2023)Zhang, Gong, Zhang, Li, Qiao, Ouyang, and
  Yue]{zhang2023metatransformer}
Yiyuan Zhang, Kaixiong Gong, Kaipeng Zhang, Hongsheng Li, Yu~Qiao, Wanli
  Ouyang, and Xiangyu Yue.
\newblock {Meta-Transformer}: A unified framework for multimodal learning.
\newblock \emph{arXiv preprint arXiv:2307.10802}, 2023.

\bibitem[Zhang et~al.(2026)Zhang, Wang, Ge, Xu, Hamm, and Reddy]{zhang2026stop}
Yunbei Zhang, Janet Wang, Yingqiang Ge, Weijie Xu, Jihun Hamm, and Chandan~K.
  Reddy.
\newblock Stop comparing {LLM} agents without disclosing the harness.
\newblock \emph{arXiv preprint arXiv:2605.23950}, 2026.

\end{thebibliography}

\clearpage
\beginappendix
\section{Termination and Scoring Rules}
\label{app:runs}

A run ends when the agent gives its final answer or reaches the limit of 40 model steps (25 minutes for Claude Code); in the latter case the last answer given is scored. A request that exceeds the input limit of the model before any answer is given counts as wrong on every item. Requests blocked by the provider's content filter are not scored, which concerns 0.4\% of the runs of \sys{} (Sense+Mind) with GPT-5.5. Confidence intervals resample the 150 test tasks and compare systems on the same tasks; averages over backbones are formed within each task before resampling.

\section{Insufficient-Information Items}
\label{app:m4}

M4 items ask for a quantity that the inputs do not determine, and a response is correct when it states that the value cannot be determined. \Cref{tab:m4} reports the share of the 73 M4 items of the test split answered this way. Native models decline most questions because they cannot open the files, so the informative comparison is among the agents. There the rate follows the backbone, from 0.17--0.59 on the open-weight models to 0.76--0.79 on GPT-6.2-sol, and the cross-check adds up to 9 points over the tools-only agent (GPT-5.5, from 0.34 to 0.43).

\begin{table}[h]
\centering
\caption{Share of M4 items for which the system states that the inputs do not determine the answer.}
\label{tab:m4}
\small
\begin{tabular}{llcccc}
\toprule
Backbone & Size & Native & Tools-only & Sense & Sense+Mind \\
\midrule
GPT-5.4-mini & & 0.79 & 0.34 & 0.32 & 0.34 \\
GPT-5.5 & & 0.89 & 0.34 & 0.38 & 0.43 \\
GPT-6.2-sol & & 0.96 & 0.76 & 0.78 & 0.79 \\
\midrule
DeepSeek-V4.1-Flash & 552B & 0.84 & 0.27 & 0.20 & 0.32 \\
Qwen3.5-122B-A10B & 122B & 0.83 & 0.24 & 0.23 & 0.17 \\
GLM-4.6V & 106B & 0.80 & 0.56 & 0.49 & 0.50 \\
Qwen4-35B-A3B & 35B & 0.81 & 0.47 & 0.45 & 0.51 \\
Gemma-4-31B & 31B & 0.90 & 0.25 & 0.26 & 0.28 \\
GLM-4.6V-Flash & 9B & 0.80 & 0.59 & 0.54 & 0.57 \\
Qwen3.5-9B & 9B & 0.85 & 0.43 & 0.39 & 0.42 \\
\bottomrule
\end{tabular}
\end{table}

\section{Comparison with Claude Code}
\label{app:cc}

\Cref{tab:cc} gives every metric for the comparison with Claude Code in \cref{sec:main}.

\begin{table}[h]
\centering
\caption{\sys{} and Claude Code on the \bench{} test split (150 tasks). Columns as in \cref{tab:main}. Best value in~bold.}
\label{tab:cc}
\footnotesize
\setlength{\tabcolsep}{4pt}
\begin{tabular}{ll c cccc cc r}
\toprule
 & & & \multicolumn{4}{c}{Perception accuracy (\%)} & \multicolumn{2}{c}{Answer acc. (\%)} & \\
\cmidrule(lr){4-7}\cmidrule(lr){8-9}
System & Backbone & Support (\%) & Synthetic & Real & Hard & All & Hard & All & Tokens \\
\midrule
Claude Code & Claude Opus~5 & 97.7 & \textbf{100.0} & \textbf{98.4} & 84.4 & 96.2 & 81.2 & 94.0 & 420k \\
\midrule
\sys{} (Sense) & GPT-5.5 & \textbf{100.0} & 99.6 & 93.6 & 85.1 & 94.9 & 85.4 & 89.4 & 94k \\
\sys{} (Sense+Mind) & GPT-5.5 & \textbf{100.0} & \textbf{100.0} & 93.9 & 88.5 & 95.9 & 87.5 & 90.6 & 333k \\
\midrule
\sys{} (Sense) & GPT-6.2-sol & \textbf{100.0} & \textbf{100.0} & 96.1 & 96.2 & \textbf{98.1} & \textbf{94.8} & 94.9 & 48k \\
\sys{} (Sense+Mind) & GPT-6.2-sol & 99.7 & 99.8 & 95.8 & \textbf{96.9} & \textbf{98.1} & \textbf{94.8} & \textbf{95.4} & 147k \\
\bottomrule
\end{tabular}
\end{table}

\section{Full Results by Modality Group}
\label{app:modality}

\begin{figure*}[!t]
\centering
\includegraphics[width=\textwidth]{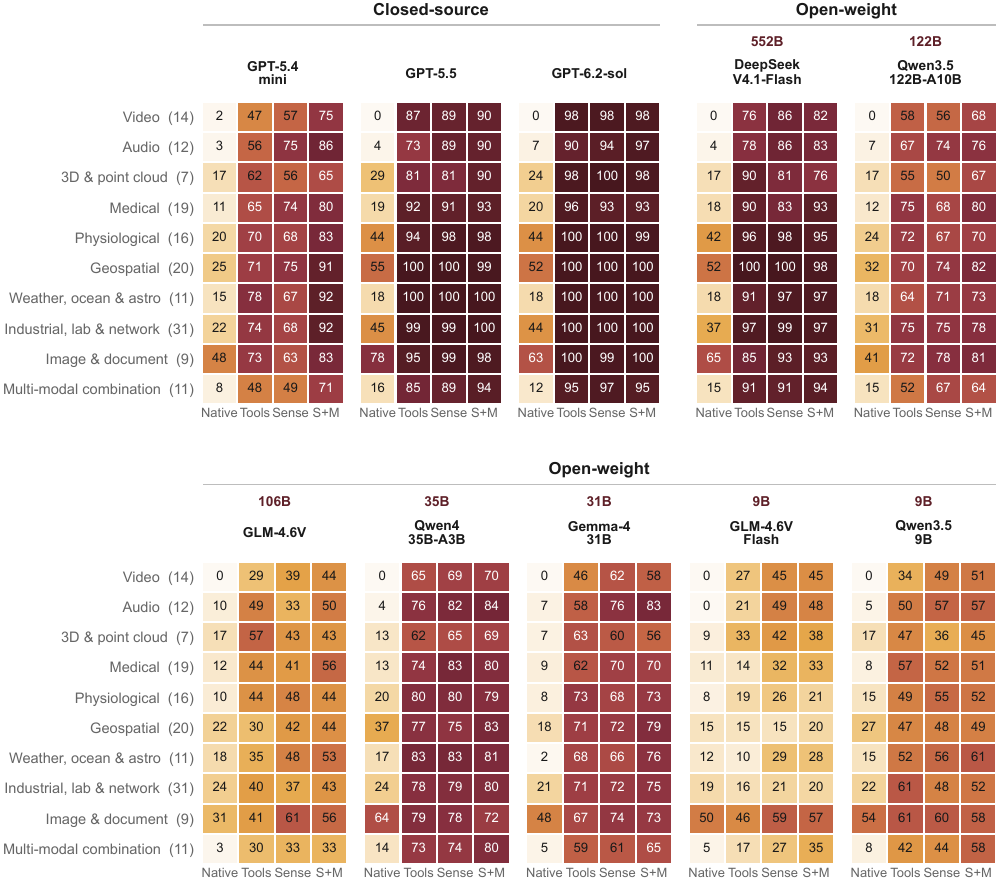}
\caption{\textbf{Perception accuracy by modality group for every system and backbone} on the test split (\%). Row labels give the number of test tasks per group, and sizes in red give the total parameters of the open-weight models. S+M: \sys{} with Sense and Mind.}
\label{fig:modalityfull}
\end{figure*}

\Cref{fig:modalityfull} extends \cref{fig:modality} to all four systems and all ten backbones.

\section{Full Results with Open-Weight Backbones}
\label{app:open}

\Cref{tab:openfull} extends \cref{tab:open} to all metrics of \cref{tab:main}. Sizes follow the official model cards and count the backbone parameters; the n-gram lookup tables that DeepSeek-V4.1-Flash (196B) and Qwen4-35B-A3B (20B) store next to the backbone are counted separately. For DeepSeek-V4.1-Flash, 16B parameters are active per generated token and 8B per prompt token. The models run with their default chat templates and sampling parameters, and GLM-4.6V, Qwen3.5-122B-A10B and Qwen4-35B-A3B use the official FP8 checkpoints.

\begin{table*}[p]
\centering
\caption{Full results of the open-weight backbones on the \bench{} test split (150 tasks). Columns as in \cref{tab:main}.
Best value per backbone in~bold.}
\label{tab:openfull}
\small
\setlength{\tabcolsep}{5pt}
\begin{tabular}{l c cccc cc r}
\toprule
 & & \multicolumn{4}{c}{Perception accuracy (\%)} & \multicolumn{2}{c}{Answer acc. (\%)} & \\
\cmidrule(lr){3-6}\cmidrule(lr){7-8}
System & Support (\%) & Synthetic & Real & Hard & All & Hard & All & Tokens \\
\midrule
\multicolumn{9}{l}{\textit{DeepSeek-V4.1-Flash} (552B parameters, 16B active)~\citep{deepseek2026v41flash}} \\
Native LLM & 33.3 & 34.4 & 26.4 & 17.7 & 28.7 & 6.2 & 14.3 & $<$1k \\
Tools-only agent & 99.2 & 98.7 & \textbf{91.5} & 71.9 & 91.0 & 53.1 & 77.4 & 392k \\
\sys{} (Sense) & 99.2 & \textbf{100.0} & 89.8 & 79.2 & \textbf{92.8} & 71.9 & \textbf{84.1} & 581k \\
\rowcolor{omnibg} \sys{} (Sense+Mind) & \textbf{100.0} & 98.1 & 90.2 & \textbf{82.3} & 92.6 & \textbf{78.1} & 83.4 & 1.45M \\
\midrule
\multicolumn{9}{l}{\textit{Qwen3.5-122B-A10B} (122B parameters, 10B active)~\citep{qwen2026qwen35}} \\
Native LLM & 27.3 & 26.6 & 17.5 & 12.5 & 21.1 & 6.2 & 7.7 & $<$1k \\
Tools-only agent & \textbf{88.6} & 74.0 & 68.3 & 53.1 & 68.0 & 28.1 & 37.4 & 218k \\
\sys{} (Sense) & 86.4 & 76.0 & 67.5 & 55.2 & 69.2 & 28.1 & 40.1 & 250k \\
\rowcolor{omnibg} \sys{} (Sense+Mind) & 86.4 & \textbf{78.6} & \textbf{78.0} & \textbf{62.5} & \textbf{75.0} & \textbf{46.9} & \textbf{50.8} & 1.04M \\
\midrule
\multicolumn{9}{l}{\textit{GLM-4.6V} (106B parameters, 12B active)~\citep{hong2025glm45v}} \\
Native LLM & 23.5 & 18.8 & 16.7 & 6.2 & 15.6 & 6.2 & 6.7 & $<$1k \\
Tools-only agent & 64.4 & 41.6 & 37.8 & 34.4 & 39.0 & 3.1 & 16.0 & 305k \\
\sys{} (Sense) & 67.4 & 43.5 & 45.9 & 31.2 & 41.6 & 9.4 & 11.8 & 51k \\
\rowcolor{omnibg} \sys{} (Sense+Mind) & \textbf{75.8} & \textbf{48.7} & \textbf{47.2} & \textbf{39.6} & \textbf{46.3} & \textbf{18.8} & \textbf{18.0} & 531k \\
\midrule
\multicolumn{9}{l}{\textit{Qwen4-35B-A3B} (35B parameters, 3B active)~\citep{qwen2026qwen4}} \\
Native LLM & 25.0 & 22.5 & 21.4 & 15.3 & 20.7 & 5.2 & 9.9 & $<$1k \\
Tools-only agent & 90.4 & 79.7 & 78.0 & 62.2 & 75.5 & \textbf{54.2} & 53.0 & 445k \\
\sys{} (Sense) & \textbf{94.7} & \textbf{82.3} & \textbf{78.3} & 66.3 & 77.8 & 49.0 & 50.2 & 615k \\
\rowcolor{omnibg} \sys{} (Sense+Mind) & 91.9 & \textbf{82.3} & 77.6 & \textbf{71.2} & \textbf{78.6} & 50.0 & \textbf{57.0} & 1.62M \\
\midrule
\multicolumn{9}{l}{\textit{Gemma-4-31B} (31B parameters)~\citep{gemma2026gemma4}} \\
Native LLM & 14.4 & 14.9 & 13.6 & 7.6 & 13.0 & 7.3 & 5.4 & $<$1k \\
Tools-only agent & 90.4 & 71.6 & 65.4 & 47.9 & 64.9 & 24.0 & 32.9 & 146k \\
\sys{} (Sense) & 89.4 & 74.0 & 70.7 & 55.2 & 69.1 & 32.3 & 38.1 & 185k \\
\rowcolor{omnibg} \sys{} (Sense+Mind) & \textbf{92.2} & \textbf{77.7} & \textbf{73.6} & \textbf{56.9} & \textbf{72.1} & \textbf{35.4} & \textbf{44.9} & 755k \\
\midrule
\multicolumn{9}{l}{\textit{GLM-4.6V-Flash} (9B parameters)~\citep{hong2025glm45v}} \\
Native LLM & 14.6 & 12.6 & 17.2 & 7.3 & 12.7 & 2.1 & 5.3 & $<$1k \\
Tools-only agent & 33.1 & 14.1 & 26.4 & 24.7 & 19.7 & 3.1 & 4.2 & 96k \\
\sys{} (Sense) & \textbf{54.5} & \textbf{23.6} & 39.8 & \textbf{37.5} & 31.0 & \textbf{10.4} & 7.7 & 35k \\
\rowcolor{omnibg} \sys{} (Sense+Mind) & \textbf{54.5} & 23.2 & \textbf{41.2} & \textbf{37.5} & \textbf{31.1} & 9.4 & \textbf{10.3} & 266k \\
\midrule
\multicolumn{9}{l}{\textit{Qwen3.5-9B} (9B parameters)~\citep{qwen2026qwen35}} \\
Native LLM & 20.2 & 19.0 & 15.2 & 12.8 & 16.7 & 7.3 & 5.8 & $<$1k \\
Tools-only agent & \textbf{73.5} & \textbf{57.4} & 48.8 & 39.2 & 51.1 & 11.5 & 18.1 & 622k \\
\sys{} (Sense) & 72.5 & 51.5 & 54.5 & 43.7 & 50.7 & 11.5 & 18.9 & 542k \\
\rowcolor{omnibg} \sys{} (Sense+Mind) & \textbf{73.5} & 52.8 & \textbf{57.2} & \textbf{47.6} & \textbf{52.9} & \textbf{17.7} & \textbf{20.7} & 2.08M \\
\bottomrule
\end{tabular}
\end{table*}

\end{document}